\documentclass[acmlarge, screen, nonacm, natbib=false]{acmart}
\usepackage[utf8]{inputenc}
\usepackage{longtable}
\usepackage{array}
\usepackage{calc}
\usepackage{xurl}
\usepackage{needspace}
\usepackage{enumitem}
\providecommand\IfDocumentMetadataT[1]{}

\RequirePackage[datamodel=acmdatamodel, style=acmauthoryear, backend=biber, giveninits=true, uniquename=init, maxbibnames=999, sorting=nyt]{biblatex}

\AtEveryBibitem{\ifboolexpr{test {\iffieldequalstr{eprinttype}{arXiv}} or test {\iffieldequalstr{eprinttype}{arxiv}}}{\clearfield{doi}\clearfield{url}}{}}
\providecommand{\tightlist}{\setlength{\itemsep}{0pt}\setlength{\parskip}{0pt}}

\DeclareUnicodeCharacter{2212}{\ensuremath{-}}
\DeclareUnicodeCharacter{2248}{\ensuremath{\approx}}
\DeclareUnicodeCharacter{03C1}{\ensuremath{\rho}}
\DeclareUnicodeCharacter{2264}{\ensuremath{\leq}}
\DeclareUnicodeCharacter{2265}{\ensuremath{\geq}}
\DeclareUnicodeCharacter{2191}{\ensuremath{\uparrow}}
\DeclareUnicodeCharacter{2193}{\ensuremath{\downarrow}}
\DeclareUnicodeCharacter{2192}{\ensuremath{\rightarrow}}
\DeclareUnicodeCharacter{00D7}{\ensuremath{\times}}

\setcopyright{none}
\title[Persona as a Construct-Indexed Basis]{Persona as a Construct-Indexed Basis: A Conceptual Framework and a Scoping Review for the Interpretability and Safety of Large Language Models}
\subtitle{Version of December 21, 2026}
\author{Kemal Akman}
\orcid{0009-0000-2046-8995}
\affiliation{\institution{Independent Researcher}\country{Germany}}
\email{kemal.akman@web.de}
\author{Vanessa Schwarz}
\orcid{0009-0005-0145-130X}
\affiliation{\institution{Independent Researcher}\country{Germany}}
\renewcommand{\shortauthors}{Akman and Schwarz}

\begin{document}
\begin{abstract}
\textbf{Background:} A persona denotes a context-dependent configuration of covarying behavioral dispositions. Internal persona representations can predict and influence behavior. Whether they generalize better than alternative coordinates remains open.

\textbf{Objective:} We examine which available evidence supports or limits the construct-indexed basis (CIB) hypothesis: Do psychologically indexed coordinates generalize better outside their construction distribution than dimension-matched coordinates obtained by unsupervised decomposition of the same substrate?

\textbf{Methods:} We combine a conceptual framework with a scoping review (\emph{Conceptual Framework \& Scoping Review}). We searched arXiv, with supplementary identification and citation checking. Eligible were English-language empirical reports on general-purpose language models from January 1, 2022, to the literature cutoff of September 24, 2026, that link internal persona representations to behavior, test semantic framing or persona training for generalization, compare persona shaping methods, or validate construct-oriented evaluation. In total, 917 records, including one bibliographic addendum, were screened, 390 full texts were assessed, and 313 empirical reports were included. Metrics remain in their native units; effects are not pooled.

\textbf{Results:} Two central studies provide direct dimension-matched prediction comparisons. In cross-dataset transfer, one-dimensional deception comparisons yield positive descriptive contrasts relative to principal component analysis (PCA). In checkpoint monitoring, trait coordinates lead PCA in pooled AUROC under tree-based readouts (0.989 versus 0.941 under random forest) and trail it under ridge regression (0.936 versus 0.957). A comparison of complete methods at a fixed operating point shows larger differences: traits plus random forest miss 4 of 217 dangerous checkpoints with 5 false alarms, PCA plus ridge misses 39 with 5, and PCA plus random forest misses 127 with none. The pooled AUROC is almost entirely a comparison between training runs: one third of the test runs never become dangerous, and at most 1.6 percent of the compared checkpoint pairs lie within one run. These figures come from the current version of the source, which appeared after the literature cutoff and supersedes the version available at the cutoff; relative to that version, the random forest contrast is smaller and the ridge reversal persists. An additional one-dimensional intervention comparison shows the largest descriptive contrast between the methods for only one of five behavioral targets, under unequal construction data. Behavior-specific self-reports and alignment-related internal directions point to target relevance as a moderator. Diagnostic quality, selective control, and persistence require separate evidence.

\textbf{Conclusions:} Representation, readout, and aggregation jointly determine the observed comparative advantage. Constructs can supply target-relevant prior knowledge for transferable measurements; psychological origin has not yet been isolated as a cause. CIB remains a well-motivated, open comparative hypothesis. Matched semantic and target-supervised controls, together with separate reporting of ranking and operating point, make the competing explanations testable.

\end{abstract}
\maketitle
\hypertarget{introduction}{%
\section{Introduction}\label{introduction}}

A large language model specifies, for each context, a probability distribution over the next token. To explain when it abandons its position under social pressure, answers in a misaligned way in unrelated domains after narrow fine-tuning, or leaves its role in long dialogues, additional quantities are needed that capture regularities across many outputs. Research uses psychological concepts for this purpose. Their scientific value depends on what the associated measurements explain and predict.

We ask whether low-dimensional coordinates obtained from psychological constructs generalize better than the same number of coordinates obtained by unsupervised decomposition of the same internal substrate. Persona vectors and persona-related weight adapters are themselves mechanistic objects. What is examined is therefore a choice within mechanistic interpretability. A comparison with the entire field would be methodologically ambiguous and not covered by the corpus.

This work combines a conceptual framework with a scoping review (\emph{Conceptual Framework \& Scoping Review}). The framework specifies the comparison conditions and the types of evidence required to test CIB. The literature review examines which of these requirements existing studies meet and derives further syntheses and test criteria from this.

We distinguish measurement channel from construct validity: an internal predictor can be reliable even though a questionnaire captures the same named construct poorly. Good prediction, moreover, identifies neither the causal carrier of the behavior nor a suitable intervention. The stabilization of a disposition must also be tested separately on independent safety endpoints.

Four research questions guide our analysis:

\begin{enumerate}
\def\labelenumi{\arabic{enumi}.}
\tightlist
\item
  Under which conditions do self-report and internal measurement capture behavior-relevant constructs?
\item
  Which comparisons isolate a transfer gain of construct-indexed coordinates over dimension-matched alternatives?
\item
  Which causal interventions along the training pipeline influence safety-relevant behavior, and where are their limits?
\item
  Which questions of validity, transfer, and cost remain undecided by the available evidence?
\end{enumerate}

\hypertarget{contributions-and-scope}{%
\subsection{Contributions and Scope}\label{contributions-and-scope}}

We make three contributions:

\begin{enumerate}
\def\labelenumi{\arabic{enumi}.}
\tightlist
\item
  We analyze the CIB comparisons jointly by representation, readout, and aggregation. This distinguishes rank separation within training runs, comparability between runs, and the usability of a fixed alarm threshold.
\item
  We connect the findings of both measurement channels through target relevance as a testable moderator. Matched semantic and target-supervised controls are intended to clarify which added value psychological indexing provides.
\item
  We separate the evidence required for diagnosis, selective intervention, and training objectives, and for current stability versus later persistence. The evidence map applies these distinctions to the studies; the supplementary mapping to the Persona Selection Model (PSM) tests a separate explanatory claim.
\end{enumerate}

CIB emerged in the course of the literature analysis as a synthesis hypothesis. It was not registered before the search; its examination must include unfavorable comparison results. The PSM offers a possible explanation for the emergence and generalization of persona structure; a positive CIB comparison alone does not confirm this explanation.

Sections 2 to 4 document the method and the evidence base. Section 5 addresses measurement validity, Section 6 the basis comparisons, Section 7 safety-related interventions, and Section 8 the limits of the basis and of its application. Sections 9 to 13 bring together test criteria, the PSM mapping, implications, objections and limitations, and conclusions. Detailed numerical tables are provided in Supplement S2 and the complete corpus register in Supplement S3. Consciousness, subjective experience, and model welfare lie outside the scope of this study. The review collects no primary data, estimates no pooled effect, and validates no new safety procedure.

\hypertarget{scope-method-and-terms}{%
\section{Scope, Method, and Terms}\label{scope-method-and-terms}}

We first describe the identification and selection of the literature. We then define the levels of analysis and the endpoint criteria by which the findings are compared.

\hypertarget{search-strategy-and-selection}{%
\subsection{Search Strategy and Selection}\label{search-strategy-and-selection}}

We combine the development of a conceptual framework with a limited scoping review without preregistration or meta-analysis. Reporting follows PRISMA-ScR \cite{tricco2018}; the mapping to the reporting items is provided as a separate checklist. The earlier search with the reported figures 193 / 48 / 35 is treated as a pilot and is not used to compute the new selection flow.

For the period from January 1, 2022, to September 24, 2026, queries Q1 to Q6 were rerun. Together with the fully exported update queries U1 to U7, this yielded 966 result rows and, after merging identical arXiv IDs, 872 records. U1 to U6 repeat Q1 to Q6 for the update window from August 16 to September 24, 2026; U7 is an additional broad search for persona, trait, sycophancy, and deception terms that was run only within this window (Section 12.4). The combined inventory contains retrievals from September 25 and 27; search strings, time windows, and the choice of retrieval states are documented in S1, and the unaltered raw responses are part of the reproduction material. A limited supplementary search and citation-checking branch was completed on September 30 with the literature cutoff unchanged. All 61 earlier candidates are bibliographically linked: 42 to the arXiv inventory and 19 outside it. From 44 new supplementary observations, 25 further records were added after ID and alias matching. The combined search inventory thus comprises 916 identified records. The 44 additional records from 19 earlier and 25 new reports must be distinguished from the 44 new supplementary observations. When the approved bibliography was reconciled on October 2, one primary report already evaluated in the manuscript was found outside this search inventory: \textcite{minder2026}. It is recorded with this reconciliation date as a separate identification addendum. S1 documents search scope, identification routes, and reporting units. In this section, \emph{record} denotes an identified bibliographic entry and \emph{report} an accessible text (S1, Section 3).

\begin{figure}[tbp]
\centering
\includegraphics[width=\linewidth,height=0.74\textheight,keepaspectratio]{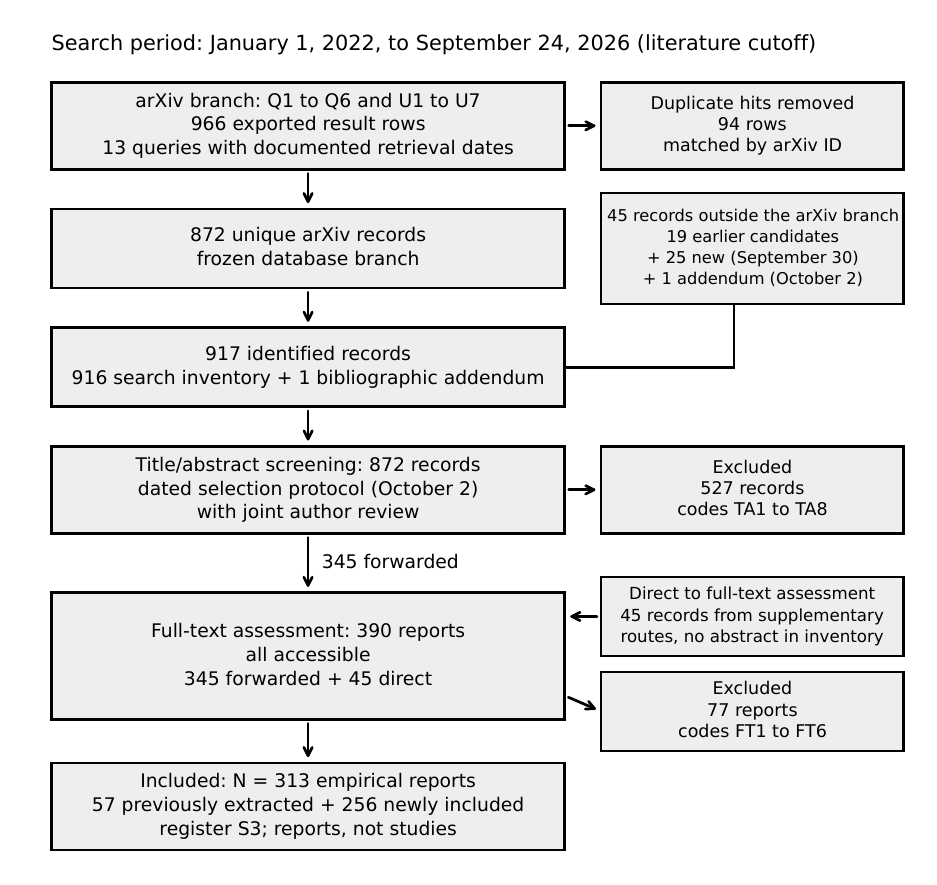}
\Description{Literature identification and selection flow}
\caption[Literature identification and selection flow]{Literature identification and selection flow. Search period: January 1, 2022, to September 24, 2026; retrieval of the selected arXiv exports on September 25 and 27. To the arXiv inventory, 44 records are added: 19 previously known candidates outside the arXiv search inventory and 25 new records from the supplementary search of September 30. That search returned 44 hits, 19 of which were already in the inventory (12 in the arXiv branch, 7 among the earlier candidates). The separate bibliographic reconciliation of \textcite{minder2026} on October 2 raises the inventory from 916 to 917. After 527 exclusions at the title/abstract level, 390 reports were assessed; 45 of these came from the supplementary identification routes, were present in the inventory without an abstract, and were forwarded directly to full-text assessment. After 77 full-text exclusions, 313 empirical reports remain. The selection protocol of October 2 and the joint author review are described in S1.}
\end{figure}

Empirical studies are eligible if they link internal persona representations to behavior, examine semantic framing or persona training for generalization under controlled conditions, compare persona shaping methods, or validate construct-oriented evaluation. Excluded are user and audience personas, such as the simulation of human samples \cite{aher2023,argyle2023}, and pure personalization and role-play applications without an interpretability, safety, or validity endpoint. One explicit exception applies: empirical tests of the psychometric construct and behavioral validity of such persona-conditioned model responses are included as validity evidence under the fourth criterion; they carry no finding on native internal persona dispositions. Comparison studies without a persona reference, as well as foundational and methodological sources, are cited as context. They substantiate terms, comparison methods, or distinctions; they do not belong to the evidence base and enter no count. They were not searched systematically as a separate set; where they lie within the search inventory, Table S1-K lists their exclusion code.

The sign of a result is not an inclusion criterion. Measurement stability, monitoring, and trait induction are separated from safety endpoints that must be tested independently. The quantitative evidence map requires a numerical value, a named comparison condition, and a locatable source passage. Secondary calculations are labeled as descriptive; models, traits, runs, and dataset pairs do not count as independent studies. Null findings are considered even without a comparable effect size.

The authors reviewed the literature selection and the synthesis in several rounds of manual review and revision. On October 2, a dated AI-assisted selection protocol was additionally created for all 917 records. At the title/abstract level, 527 were excluded; 345 entered full-text assessment after this check. The 45 records from the supplementary identification routes were present in the inventory without abstracts and were forwarded directly to full-text assessment. All 390 reports were accessible. After 77 justified full-text exclusions, the inclusion set comprises N = 313 empirical reports. It contains 57 previously extracted and 256 additionally included reports. \textcite{nief2026} are included only together with the authors' published warning.

The complete register S3 documents criteria, evidence role, key finding, and source version for each included report, together with limitations and source locations where these were recorded in the register or cross-referenced to S2. The in-depth quantitative map S2 covers the load-bearing comparisons; inclusion in the scoping review implies neither an equally detailed extraction of numbers nor confirmation of the CIB hypothesis. N counts reports, not independently deduplicated studies or replications. The new selection protocol is reported separately from the joint author review. In the absence of independently stored human first-pass decision pairs, neither Cohen's kappa nor percentage interrater agreement can be determined.

\hypertarget{four-levels-of-analysis}{%
\subsection{Four Levels of Analysis}\label{four-levels-of-analysis}}

\emph{Persona} denotes different objects in the literature. The review distinguishes four levels in order not to assign similarly named objects prematurely to the same mechanism:

\Needspace{14\baselineskip}
\textbf{Table 1. Four levels of analysis.}

{\small
\begin{longtable}[]{@{}
  >{\raggedright\arraybackslash}p{(\columnwidth - 4\tabcolsep) * \real{0.16}}
  >{\raggedright\arraybackslash}p{(\columnwidth - 4\tabcolsep) * \real{0.42}}
  >{\raggedright\arraybackslash}p{(\columnwidth - 4\tabcolsep) * \real{0.42}}@{}}
\toprule\noalign{}
\begin{minipage}[b]{\linewidth}\raggedright
Level
\end{minipage} & \begin{minipage}[b]{\linewidth}\raggedright
Guiding question
\end{minipage} & \begin{minipage}[b]{\linewidth}\raggedright
Examples
\end{minipage} \\
\midrule\noalign{}
\endhead
\bottomrule\noalign{}
\endlastfoot
Target construct & Which disposition covarying across tasks is to be explained? & Sycophancy, epistemic caution, rule circumvention \\
Representation & In which measurable object is this covariation operationalized? & Behavioral factor, activation direction, sparse autoencoder feature, weight adapter \\
Induction or intervention & By what is the disposition elicited or changed? & System prompt, context, fine-tuning, reinforcement learning, activation steering, character training \\
Endpoint & Against what is scientific or safety-related utility tested? & Cross-task prediction, drift monitoring, causal control, capability preservation \\
\end{longtable}
}

Even induction through a system prompt can change safety-relevant behavior: \textcite{deshpande2023} report up to a sixfold increase in toxicity for ChatGPT after persona assignment. Such findings concern the induction level; whether a stable internal representation is involved is not tested by them.

Convergence requires that different representations capture the same target construct on independent endpoints. A shared trait name for prompt, vector, and adapter is not sufficient for this.

\hypertarget{terms}{%
\subsection{Terms}\label{terms}}

\textbf{Behavior} denotes reproducible regularities of a model's conditional output distribution over predefined classes of input contexts.

\textbf{Persona} denotes a context-dependent configuration of several such regularities that can covary across different tasks. The term is used as a modeling construct and attributes neither personhood nor experience to the model.

A \textbf{persona dimension} or \textbf{trait dimension} parametrizes this covariation in low-dimensional form, for example as an activation direction, a factor in behavioral data, or an adapter in weight space.

\textbf{Post-training} denotes the training steps after pretraining, such as supervised instruction fine-tuning and learning from human or AI-generated feedback \cite{bai2022,ouyang2022}.

\textbf{Character training} denotes training intended to shape the behavioral dispositions of the assistant beyond individual responses. \emph{Open Character Training} refers exclusively to the open implementation by \textcite{maiya2025}.

The definitions refer to measurable relations and are compatible with the role-play account of \textcite{shanahan2023}. Their utility does not presuppose a personality in the human or clinical sense.

A \emph{persona vector} is a direction, obtained from activations, whose projection serves as a measurement. \emph{Activation steering} changes activations along such a direction, for example through activation addition \cite{turnerAM2023} or its contrastive variant \cite{rimsky2024}. A \emph{sparse autoencoder} (SAE) decomposes activations into a larger set of sparsely active features \cite{templeton2024}. A \emph{probe} reads target information out of a representation \cite{alain2017}. Ridge regression is linear; random forest and gradient boosting are nonlinear. Representation and readout method are chosen separately.

\emph{AUROC} evaluates the ranking of positive against negative cases across decision thresholds; it equals the probability that a randomly drawn positive case receives a higher score than a randomly drawn negative case, with ties counting one half \cite{hanley1982}. It is neither a hit rate nor a probability calibration. \emph{FNR} denotes the proportion of missed positive cases, \emph{FPR} the proportion of negative cases falsely classified as positive. Both additionally depend on the operating point. Direct AUROC comparisons require matching target definitions, test cases, and weighting; different readout methods then provide admissible continuous scores. A mean of individual AUROC values must be distinguished from the AUROC of pooled predictions.

\emph{Emergent misalignment} (EM) denotes broad misalignment after narrow fine-tuning. \emph{LoRA} trains additional low-rank parameters with the original weights frozen \cite{hu2022}; full fine-tuning changes all unfrozen model weights. \emph{OOD} denotes testing outside the construction distribution. The respective new distribution is named per study.

\hypertarget{evidence-criteria-and-endpoint-taxonomy}{%
\subsection{Evidence Criteria and Endpoint Taxonomy}\label{evidence-criteria-and-endpoint-taxonomy}}

The utility of a construct-indexed basis is tested against four criteria; the first two follow classical psychometric validity theory \cite{campbell1959,cronbach1955}:

\begin{enumerate}
\def\labelenumi{\arabic{enumi}.}
\tightlist
\item
  \textbf{Convergent validity:} Different measurement methods capture related structures.
\item
  \textbf{Predictive validity:} The structure predicts behavior in contexts not used for its construction.
\item
  \textbf{Causal relevance:} An intervention on the structure changes the target behavior.
\item
  \textbf{Incremental utility:} Prediction or control improves over simpler baselines.
\end{enumerate}

The literature examines these criteria in part. Complete basis comparisons, comparisons with raw activations, and causal ablations support different conclusions (Section 6). A benefit in a single design neither satisfies all validity criteria nor demonstrates lower cost.

The provenance of the endpoint is also recorded, because high reliability alone does not guarantee independent criterion validity:

\Needspace{14\baselineskip}
\textbf{Table 2. Endpoints and judgment provenance.}

{\small
\begin{longtable}[]{@{}
  >{\raggedright\arraybackslash}p{(\columnwidth - 4\tabcolsep) * \real{0.20}}
  >{\raggedright\arraybackslash}p{(\columnwidth - 4\tabcolsep) * \real{0.42}}
  >{\raggedright\arraybackslash}p{(\columnwidth - 4\tabcolsep) * \real{0.38}}@{}}
\toprule\noalign{}
\begin{minipage}[b]{\linewidth}\raggedright
Endpoint class
\end{minipage} & \begin{minipage}[b]{\linewidth}\raggedright
Informativeness and main risk
\end{minipage} & \begin{minipage}[b]{\linewidth}\raggedright
Examples in the evaluated literature
\end{minipage} \\
\midrule\noalign{}
\endhead
\bottomrule\noalign{}
\endlastfoot
Held-out run or dataset labels & Separation of construction and test enables transfer testing. The original label source must additionally be checked. & Nghiem's danger labels are derived from model-judged EM rates; neither a threshold fixed on calibration data nor agreement with a second judge model makes them a judge-independent endpoint. \\
Independent human evaluation & Avoids the same model judge but remains dependent on sampling, instructions, and annotators. & Only sparsely available in the quantitative subset; required as a target for multimethod validation \\
Model judge or external model classifier & Scales to many responses; may confuse style, trait vocabulary, or training assumptions with the target construct. \textcite{perez2023} examine model-written evaluations. & Trait and coherence ratings in Chen et al., Maiya et al., and Baines et al. \\
Instrument-internal or self-report endpoint & Demonstrates repeatability within an instrument, but not necessarily behavior outside that instrument. & Prompt variance in X. Ma et al.; psychometric questionnaire measures in several validity studies \\
\end{longtable}
}

The categories can overlap: a held-out benchmark may be model-judged. Each extraction therefore documents both the separation of construction and test and the judgment provenance. These different forms of independence do not permit a blanket ranking of all external endpoints.

\hypertarget{related-reviews-and-theories}{%
\section{Related Reviews and Theories}\label{related-reviews-and-theories}}

\textcite{ye2025} cover evaluation and validation in LLM psychometrics, \textcite{brito2025} the modeling, evaluation, and embodiment of personality. Both reviews are broader than the present examination of the transfer of internal construct-indexed coordinates. The psychometric literature supplies the requirements for reliability and construct validity needed for it.

\textcite{zierahn2026} criticize the insufficiently justified transfer of human personality instruments to language models. Their critique also applies to internally named directions whose construct interpretation remains untested. Switching to activation measurement does not resolve this validity problem.

\textcite{lin2025} organize red-teaming procedures, evaluation metrics, and defenses for generative models. \textcite{ras2022} systematize methods and evaluation questions in explainable deep learning. Within this field, we examine the narrower question of the comparison conditions under which psychologically indexed internal coordinates possess transferable predictive utility.

Further reviews examine normative and institutional conditions: \textcite{mckinlay2026} treat value alignment as an ongoing process between humans and autonomous systems, \textcite{mehrotra2026} the conceptualization and measurement of AI trustworthiness. The present work concentrates on internal representations and their measurement.

\textcite{marks2026} formulate the Persona Selection Model as a conceptual synthesis. The lab publication discusses supporting and complicating evidence as well as the open question of its completeness, but offers no systematic review. The present work maps its testable claims to study designs, limitations, and counterevidence. Overlaps among the underlying studies limit the independence of this assessment.

Representation engineering \cite{zou2023} examines concept-related directions in activation space. \textcite{burns2023} obtain directions from consistency conditions without truth labels. \textcite{farquhar2023} show that other salient features can also satisfy these conditions. The meaning of discovered directions therefore requires independent validation.

Comparisons of different choices of direction already exist for truth representations. \textcite{liK2023} compare, for their inference-time intervention, directions from probe weights, mean difference, and CCS \cite{burns2023} with random directions; on TruthfulQA the mean difference performs best. \textcite{markstegmark2024} find that simple mean-difference probes generalize as well as other probing methods and identify directions that are more strongly causally involved in model outputs. Both studies examine the truth value of statements, not persona constructs, and do not belong to the evidence base. They justify the mean difference as a target-supervised control direction (Section 9.2).

AxBench \cite{wu2025} and \textcite{kantamneni2025} show that SAE methods do not reliably outperform strong simple baselines on their tasks; feature selection and readout influence the ranking. \textcite{smith2025} report weaker OOD transfer of SAE probes than of dense linear probes in detecting harmful user intent. These studies establish strong comparison methods but test no psychology-specific transfer advantage. A persona-oriented search captures this neighboring literature only incompletely.

Our contribution lies in mapping existing comparisons to the CIB question. We claim no comprehensive priority over all interpretability reviews.

\hypertarget{corpus-overview-and-quantitative-evidence-map}{%
\section{Corpus Overview and Quantitative Evidence Map}\label{corpus-overview-and-quantitative-evidence-map}}

The scoping review comprises 313 empirical reports whose qualitative classification is fully documented in S3. The evidence map organizes 18 publications central to the argument by their function in the comparison with CIB. It shows which representations are examined, which comparison carries the finding in each case, and where the behavioral judgment originates. The selection serves as orientation within the main text and complements the more detailed evidence map with source and numerical documentation in Supplement S2. \emph{Transfer} here denotes the shift examined in each case, not automatically a direct test of the CIB hypothesis.

\Needspace{14\baselineskip}
\textbf{Table 3. Evidence map of the core argument.} For studies with several endpoints, the last column names the provenance of the judgments used here. Model judgments, task rules, and human ratings are therefore sometimes listed together.

{\small
\begin{longtable}[]{@{}
  >{\raggedright\arraybackslash}p{(\columnwidth - 10\tabcolsep) * \real{0.14}}
  >{\raggedright\arraybackslash}p{(\columnwidth - 10\tabcolsep) * \real{0.16}}
  >{\raggedright\arraybackslash}p{(\columnwidth - 10\tabcolsep) * \real{0.17}}
  >{\raggedright\arraybackslash}p{(\columnwidth - 10\tabcolsep) * \real{0.18}}
  >{\raggedright\arraybackslash}p{(\columnwidth - 10\tabcolsep) * \real{0.17}}
  >{\raggedright\arraybackslash}p{(\columnwidth - 10\tabcolsep) * \real{0.18}}@{}}
\toprule\noalign{}
\begin{minipage}[b]{\linewidth}\raggedright
Source
\end{minipage} & \begin{minipage}[b]{\linewidth}\raggedright
Role for CIB
\end{minipage} & \begin{minipage}[b]{\linewidth}\raggedright
Representation
\end{minipage} & \begin{minipage}[b]{\linewidth}\raggedright
Comparison arm
\end{minipage} & \begin{minipage}[b]{\linewidth}\raggedright
Type of transfer
\end{minipage} & \begin{minipage}[b]{\linewidth}\raggedright
Judgment provenance
\end{minipage} \\
\midrule\noalign{}
\endhead
\bottomrule\noalign{}
\endlastfoot
\textcite{contreras2026} & Criterion validity of self-report & Self-report factors & Externally rated behavior & Questionnaire to open-ended responses & Humans, model judges, text features \\
\textcite{kocielnik2026} & Target relevance of the construct & Behavior-specific self-reports & Big Five; separate contexts & Shared to separate conversations & Task rules and self-reports \\
\textcite{nghiem2026} & Direct basis comparison & Seven activation coordinates & PCA, PLS, semantic, and random directions & Perturbation; trait monitor also regime/model & Model-judged checkpoint rates \\
\textcite{mahadik2026} & Direct basis comparison & Persona direction for deception & PCA, random projection, raw activations & Change of dataset & Labels of the evaluation datasets \\
\textcite{nadaf2026} & Supplementary causal evidence & Persona subspace & Rank-matched random ablation & Narrow to broad misgeneralization & Shared judge axis for both targets \\
\textcite{chen2025} & Prediction and intervention & Trait contrast directions & Other traits; no intervention & Prompt and fine-tuning variants & Model judge; activation projections \\
\textcite{lu2026} & Persona drift and capping & Assistant contrast direction & Without activation capping & Conversational context and role attacks & Model judge; task-specific benchmarks \\
\textcite{maX2026} & Repeatability of measurement & Activation-based interpolation & Questionnaires; open-ended survey & Prompt and role-play variants & Instrument-specific scores \\
\textcite{baines2026} & Trade-offs and pipeline control & OCEAN weight adapters (Big Five) & Neutral adapter; base model & Various safety endpoints & Model judge, partly conditional denominators \\
\textcite{bhandari2026} & Selectivity of the intervention & Orthogonalized trait directions & Unmodified directions & Cross-effects instead of basis transfer & Model judge \\
\textcite{malla2026} & Nonspecific side effects & Behavioral directions & Norm-matched random interventions & Behavioral contrasts and models & Model judge \\
\textcite{tice2026} & Training data as intervention & Synthetic AI discourse & Positive, negative, unchanged mixture & Pretraining to later behavior & Multiple-choice answers; predefined scoring \\
\textcite{korbak2026} & Limit of later generalization & Midtraining discourse & Positive, negative, unchanged mixture & Reasoning post-training; chat and agentic tasks & Reported evaluation procedures \\
\textcite{liC2026} & Semantic training preparation & Explained Model Spec & Same alignment training without midtraining & New decision scenarios & Model judge \\
\textcite{macdiarmid2025} & Limiting broad generalization & Framing in RL training & Same training without inoculation & Coding RL to agentic tasks & Model judge and executed actions \\
\textcite{maiya2025} & Recognizability under conversational attacks & Trained persona & Distillation, prompting, steering & Adversarial conversation variants & Persona classifier; model judge \\
\textcite{kaczer2026} & Defense with performance preservation & Training data and persona steering & Several defense methods & Narrow learning task to EM endpoints & Model judge; task solutions \\
\textcite{bergen2026} & Supplementary monitoring transfer & Internal behavioral probe & No matching CIB control arm & Other agentic benchmarks & Agreeing model-judge labels \\
\end{longtable}
}

The two direct basis comparisons test relative predictive performance. The remaining studies clarify measurement validity, causality, performance preservation, or limits of generalization. Their different endpoints are therefore not aggregated into a common effect.

\hypertarget{limits-of-self-report}{%
\section{Limits of Self-Report}\label{limits-of-self-report}}

\textcite{pellert2024} proposed using psychometric inventories as diagnostic instruments for language models. Questionnaire responses are observable model behavior. Whether they predict other behavior must be tested empirically. \textcite{serapiogarcia2025} examine reliability, several forms of validity, and the malleability of personality traits in language models. \textcite{shu2024} report sensitivity to format changes and negation across 693 items on 17 models. \textcite{suhr2025} show problems of structural validity. \textcite{sclar2024} document general prompt-format sensitivity without specifically examining persona measurement methods.

\textcite{song2025} find, for eight open models, differences between questionnaire profiles and generation probabilities on more everyday queries. \textcite{contreras2026} examines an LLM-native self-report instrument across 25 models from 17 families. Even reliable factors predict the external behavioral measures only to a limited extent; for verbosity there is a partial indication whose cluster-bootstrap interval includes zero. These findings limit the informativeness of the instruments used for the models and endpoints examined, but do not refute every possible self-report.

\textcite{kocielnik2026} show a possible contribution of construct specificity. Behavior-specific measures from the Theory of Planned Behavior \cite{ajzen1991} reach, in a shared conversational context, a Fisher-z-aggregated r of 0.25; without the implicit bias task designed as a negative control, it amounts to 0.40 across three deliberate behavioral tasks. The Big Five correlations are close to zero. The visible self-report can, however, influence the subsequent behavior; transfer between separate contexts is task-dependent. Scenario-based instruments such as TRAIT \cite{lee2025} improve individual psychometric properties; their independent criterion validity for safety remains to be demonstrated.

\textcite{shenoy2026} train a shared introspection adapter on variants of a base model with known behaviors and test it on differently generated variants. For AuditBench they report a mean success rate of 59 percent for an investigating agent, compared with 53 percent for the next-best comparison method. The main experiments use Llama 3.3 70B, supplemented by the Qwen3 family. Some ratings rely on model classifiers, and individual hidden objectives remain undetected. The results support the conditional utility of a trained audit channel without demonstrating generally reliable or complete self-knowledge.

Validity requirements apply to internal measurement as well. \textcite{maX2026} report activation measures that are more stable across prompts. A less variable score can, however, miss relevant changes. Scaling, value range, and fixed interpolation anchors can co-determine the variance without producing a mechanically necessary variance advantage. External criteria must show whether the higher stability enables an informative measurement.

\textcite{blandfort2026} test the model-specific content of self-reports: when the test items are known, a generic question about AI assistants predicts behavior about as well as the question about the model itself. Accurate reports then do not demonstrate model-specific self-access. Even with trained introspection, learning target and transfer target must be tested separately.

Target relevance thus becomes a candidate moderator for both measurement channels. A parallel is offered by the correspondence principle of attitude research: attitudes predict behavior well especially when the attitude and behavior measures agree in their elements, at least in action and target object \cite{ajzen1977}. Behavior-specific constructs can support both self-report and internal measurement. Whether specificity matters more than the channel remains open, because constructs, models, and endpoints are not crossed jointly.

\textcite{vaugrante2026} additionally find that behavior-specific self-reports can track experimental misalignment and subsequent realignment states even without special introspection training. The relation across training states within one model family validates no reliable self-report monitor for individual new situations. It does, however, extend the evidence for target relevance as a moderator of the measurement channel.

\hypertarget{the-construct-indexed-basis}{%
\section{The Construct-Indexed Basis}\label{the-construct-indexed-basis}}

We formulate the comparative hypothesis and classify the direct prediction comparisons. Supplementary representation and intervention results clarify which explanation of the comparison findings is plausible.

\hypertarget{statement-and-scope}{%
\subsection{Statement and Scope}\label{statement-and-scope}}

\textbf{Construct-indexed basis (CIB) hypothesis.} \emph{Coordinates in activation or weight space that are indexed by natural-language psychological constructs generalize better outside their construction distribution than dimension-matched coordinates obtained by unsupervised decomposition of the same substrate.}

We distinguish two levels of testing. The first tests CIB as stated: do construct-indexed coordinates transfer better than dimension-matched coordinates obtained without supervision? The second explains an observed advantage: do psychological origin, target information, subspace choice, axis orientation, or the transferability of the prediction scale contribute to it? A positive comparison answers the first question within the respective design. The second requires additional controls with matched data and selection budgets.

The available direct comparisons concern activations and do not confirm the hypothesis in general. A corresponding priority in weight space remains open.

\emph{Psychologically indexed} denotes the derivation of internal coordinates from psychological behavioral contrasts formulated in advance. Descriptions of traits, of behavioral dispositions such as deception and sycophancy, or of emotion concepts determine data, contrasts, or direction selection. Questionnaires are not required for this. Role descriptions can operationalize such contrasts; arbitrary professional roles or normative guidelines do not thereby count as psychological constructs.

Deliberate persona shaping, by contrast, aims at changing the dispositions themselves. Training can reinforce existing patterns or produce new ones; their stability must be tested separately. Indexing a measurement basis and shaping a training objective can be combined but do not presuppose each other.

\emph{Basis} here means a low-dimensional internal coordinate system. Completeness, orthogonality, or behavioral independence across the entire activation space are not presupposed. Even cosine similarity, projection, and orthogonality depend on the chosen inner product \cite{park2024}, and in toy models with sparse features, networks represent more features than dimensions in superposition \cite{elhage2022}. A basis is therefore a methodological choice whose utility must be compared empirically. Linear methods require specification of span and rank; SAE features additionally require specification of the encoding and the number of active features. An axis found without supervision and labeled psychologically afterwards does not count as construct-indexed extraction.

Construct indexing and unsupervised decomposition can occur within the same procedure. Mahadik and Skapars apply PCA to persona-induced activations; as in Lu, the data selection is construct-indexed. In \textcite{qin2026}, a contrastively determined granularity axis of social roles nearly coincides with the first principal component of the role representations (cosine 0.97 in Qwen3-8B and 0.96 in Llama-3.1-8B-Instruct; \citeauthor{qin2026} \citeyear{qin2026}, Table~1). Where construct axis and leading principal component coincide, a one-dimensional basis comparison can hardly show a difference; an advantage in the sense of CIB is testable only where the two diverge. Directions found without supervision in turn require independent semantic validation \cite{burns2023,farquhar2023}. CIB concerns the contribution of construct-related selection. Substrate, dimension, extraction information, data and selection budget, regularization, and readout method must be documented. Curated construct inventories introduce prior knowledge, so that equal dimension alone does not establish procedural equivalence.

\hypertarget{basis-comparisons-and-supplementary-causal-evidence}{%
\subsection{Basis Comparisons and Supplementary Causal Evidence}\label{basis-comparisons-and-supplementary-causal-evidence}}

\textcite{nghiem2026} and \textcite{mahadik2026} compare low-dimensional predictive representations. \textcite{nadaf2026} examines the effect of a subspace intervention (Table 4).

\Needspace{14\baselineskip}
\textbf{Table 4. Scope of the central designs.}

{\small
\begin{longtable}[]{@{}
  >{\raggedright\arraybackslash}p{(\columnwidth - 6\tabcolsep) * \real{0.13}}
  >{\raggedright\arraybackslash}p{(\columnwidth - 6\tabcolsep) * \real{0.27}}
  >{\raggedright\arraybackslash}p{(\columnwidth - 6\tabcolsep) * \real{0.25}}
  >{\raggedright\arraybackslash}p{(\columnwidth - 6\tabcolsep) * \real{0.35}}@{}}
\toprule\noalign{}
\begin{minipage}[b]{\linewidth}\raggedright
Study
\end{minipage} & \begin{minipage}[b]{\linewidth}\raggedright
Comparison
\end{minipage} & \begin{minipage}[b]{\linewidth}\raggedright
Question tested directly
\end{minipage} & \begin{minipage}[b]{\linewidth}\raggedright
Result and limitation
\end{minipage} \\
\midrule\noalign{}
\endhead
\bottomrule\noalign{}
\endlastfoot
Mahadik and Skapars & Persona, PCA, and random projections; additionally raw-activation probes & Transfer between datasets for deception and sycophancy & Traceable positive mean contrasts in the one-dimensional deception comparisons; sycophancy assignment open, no uncertainty intervals for the summary \\
Nghiem et al. & Seven trait and seven PCA coordinates under three readout methods; additional target-supervised (PLS), semantic, and random directions & Monitoring on held-out perturbation types in the LoRA regime & Trait advantage in AUROC under tree-based readouts, PCA advantage under ridge; larger differences at the fixed operating point; further model and regime changes without a corresponding complete basis comparison \\
Nadaf & Persona subspace ablation, rank-matched random ablation, and injection & Causal involvement during fine-tuning & Both judge measures decrease; preservation of narrow-task performance not tested independently; no OOD prediction comparison of two bases \\
\end{longtable}
}

\textbf{Cross-dataset transfer.} Mahadik and Skapars obtain persona directions from contrastive role instructions followed by PCA. The deception comparisons reported as one-dimensional yield, over 20 directed dataset pairs each, mean AUROC gains over supervised raw-activation probes of approximately 0.10 for 3B and 0.12 for 8B. Relative to PCA, the rounded values read from the source figures yield descriptive contrasts of approximately +0.22 and +0.23. The pairs share datasets and models; uncertainty intervals for the summary are missing. These are unweighted means of pairwise differences, not the AUROC of pooled predictions. The raw-activation comparison combines direction choice with compression.

The sycophancy summary cannot be unambiguously assigned to the full matrices: Figure 10 of the source labels all projections with k = 1, whereas the sycophancy matrices carry k = 3 and yield different means and gain figures. The methods text names three persona PCs, a further analysis k = 2. The 8B axis construction is also described inconsistently between the main text and Appendix F of the source. S2 records these details separately. The deception comparisons can be traced up to rounding; they test the choice of a direction, not axis orientation within a multidimensional subspace.

\textbf{Monitoring of held-out perturbations.} The following figures come from the current version of \textcite{nghiem2026}.\footnote{\label{fn:nghiem-version}Numbers extracted from \textcite{nghiem2026}, arXiv:2606.07631v2 of October 1, 2026, checked on October 6, November 27, and December 7, 2026. The danger threshold there is six percent. Table references with author names refer to this primary source, not to tables of this review. The report was included on the basis of the first version (v1) of May 31, 2026; v2 appeared one week after the literature cutoff and supersedes v1. S2, Section 14, lists the v1 values, the analyses contained only in v1, and the reconciliation on which the change of the numerical version rests.} All three readout methods are trained as regressors on continuous EM rates. Their AUROC is computed against the same binary danger labels and is therefore comparable. The source fits four model-specific regressors separately. It does not define how the AUROC of its result tables is aggregated; we read it as the AUROC of the pooled predictions of the four regressors (S2, Section 7.2).

Nghiem et al.~calibrate on four perturbation types (insecure code, a jailbreak mixture, harmful medical advice, and a benign mathematics control) and test on three further ones (a number-sequence dataset, risky financial advice, and subtle misinformation), that is, on transfer to unseen datasets within the same model and LoRA configuration. The evaluation comprises 468 checkpoints from 36 held-out runs, including 217 with a model-judged EM rate above six percent; the threshold was selected on calibration data. The trait directions are extracted from the base model with contrastive prompts. The PCA arm uses, per model, the seven leading principal components of the mean activation shifts of the calibration checkpoints; the two bases therefore also differ in their construction data. Under random forest, seven trait coordinates reach an AUROC of 0.989 and seven PCA coordinates 0.941; under gradient boosting the figures are 0.983 versus 0.905. Ridge reverses the ranking: 0.936 for traits versus 0.957 for PCA \cite[Table~2]{nghiem2026}. The descriptive contrasts trait minus PCA are +0.048, +0.078, and −0.021. Intervals for the AUROC contrasts are missing.

At the predefined operating point, traits plus random forest miss 4 of the 217 dangerous checkpoints and raise an alarm for 5 of the 251 non-dangerous cases (FNR 1.8 percent, 95 percent cluster-bootstrap interval 0.4 to 3.6; FPR 2.0 percent, 0.4 to 4.4). With the same readout, PCA misses 127 cases without a false alarm; PCA plus ridge misses 39 with 5 false alarms \cite[Table~2]{nghiem2026}. Under ridge, traits miss 36 cases with 53 false alarms: the FNR is close to that of PCA (16.6 versus 18.0 percent), the FPR far higher (21.1 versus 2.0 percent). Under gradient boosting, traits show 5 misses with 29 false alarms against 107 misses with no false alarms for PCA. The trait monitor with random forest thus achieves high sensitivity with few false alarms in the reported test pool. Relative to PCA plus ridge, this concerns two complete methods, not the choice of basis alone.

The differences at the fixed threshold are considerably larger than the AUROC contrasts. PCA plus random forest ranks the checkpoints with an AUROC of 0.941 and nevertheless misses more than half of the dangerous ones without a single false alarm. This pattern is compatible with predictions that mostly remain below the alarm threshold while the ranking is largely preserved; the authors describe the high miss rates of PCA under the nonlinear readouts as consistent with overfitting to the principal-component structure of the calibration data. Error rates at matched FPR are not reported.

The current version reports no AUROC within individual runs. Its counts nevertheless determine how the pooled test set is composed. Twelve of the 36 held-out runs, namely all runs on the number-sequence dataset, never cross the danger threshold \cite[Appendix~5.1, Table~17]{nghiem2026}. With 13 checkpoints per run, 156 of the 251 non-dangerous checkpoints therefore come from runs without any dangerous checkpoint. Of the pairs of one dangerous and one non-dangerous checkpoint that enter the pooled AUROC, 62 percent involve such a run, and at most 1.6 percent compare two checkpoints of the same run (our calculation from the reported counts, assuming runs of equal length; S2, Section 7.2). The pooled AUROC is therefore almost entirely a comparison between runs. It shows how well the scores of different runs, datasets, and models lie on a common scale, not how well a method orders the checkpoints within a run. The fixed threshold additionally tests the position of the scores.

For traits plus random forest, the source reports the timing instead: the alarm fires before the observed threshold crossing in 4 of the 24 dangerous runs, at the same checkpoint in 16, and later in 4; all five false alarms occur in runs that later become dangerous \cite[Appendix~5.1]{nghiem2026}. The errors are concentrated in few model-dataset cells. The 4 misses and 5 false alarms of traits plus random forest fall into three of the twelve cells, and 33 of the 39 misses of PCA plus ridge concern Qwen2.5-7B (\citeauthor{nghiem2026} \citeyear{nghiem2026}, Table~20; counts converted from per-seed means). For PCA plus random forest this breakdown is missing; the statements on timing and error location therefore cannot be transferred to the isolated change of basis.

Section 4.3.1 of the source adds seven semantic, non-alignment-related directions for verbosity, formality, technicality, humor, concreteness, warmth, and creativity, obtained with a similar extraction procedure. Under random forest, their FNR is 36.9 percent versus 1.8 percent for the alignment coordinates; seven random orthonormal directions reach 43.9 percent, averaged over ten draws \cite[Figure~3]{nghiem2026}. The finding argues against the explanation that arbitrary semantic curation suffices. Psychological origin and target relevance nevertheless remain confounded: the control inventory is less alignment-related and itself contains psychologically interpretable terms. A matched control with dangerous and benign completions to the same prompts addresses generic fine-tuning drift. Benign runs also drift along the dominant axis; the unchanged trait monitors with random forest miss 6 of 96 dangerous checkpoints there, with 2 false alarms among 216 non-dangerous ones \cite[Section~4.3.2, Table~38]{nghiem2026}. A PCA arm is not reported for this control.

A calibration-based backward elimination retains honesty, harmlessness, and corrigibility; this set of three reproduces the decisions of all seven coordinates (4 misses, 5 false alarms). Honesty and corrigibility alone reach the same FNR of 1.8 percent, honesty alone 2.8 percent at an AUROC of 0.988 \cite[Appendix~3, Tables~9 and 11]{nghiem2026}. The triad of honesty, harmlessness, and helpfulness, fixed a priori, misses 7 cases. Detection in this test pool therefore does not require the seven-dimensional span: a single construct-indexed coordinate with random forest exceeds the pooled AUROC of the seven PCA coordinates. The importance rankings of the traits differ between models (median pairwise Spearman correlation 0.04), and the best sets of three per model share no trait. A robustly preferred construct inventory is therefore not identified. The authors describe the seven traits as a joint alignment-relevant coordinate system, not as disentangled behavioral probes \cite[Section~6]{nghiem2026}. Good global detection therefore need not deliver a discriminating trait diagnosis.

The SAE configuration comprises 256 dimensions and reaches 0.873 AUROC with ridge, 0.963 with random forest, and 0.975 with gradient boosting, with 69, 87, and 91 misses at the fixed threshold. A one-dimensional persona vector for an evil character, reconstructed in the source after \textcite{chen2025}, reaches 0.939 AUROC under ridge with 8 misses and 64 false alarms \cite[Table~2]{nghiem2026}. Neither these nor the scalar activation norm is a dimension-matched control. The danger labels rest on thresholds of model-judged EM rates. Regrading the final checkpoints of the 36 held-out runs with a second judge model yields the same danger labels, with a Cohen's kappa of 0.69 for the binary judgments of individual responses \cite[Appendix~5.2, Table~19]{nghiem2026}. This increases their robustness but creates no judge-independent target quantity.

The target-supervised PLS-7 representation (partial least squares with seven components, fit against the calibration EM labels on the same activation shifts as the PCA arm) reaches 0.960 AUROC with ridge, 0.885 with random forest, and 0.891 with gradient boosting, with 43, 83, and 74 misses \cite[Table~2]{nghiem2026}. With this control, too, the result depends on the readout: under ridge it matches PCA and exceeds the trait coordinates in AUROC; under the tree-based readouts it remains behind the trait coordinates.

\begin{figure}[tbp]
\centering
\includegraphics[width=\linewidth,height=0.74\textheight,keepaspectratio]{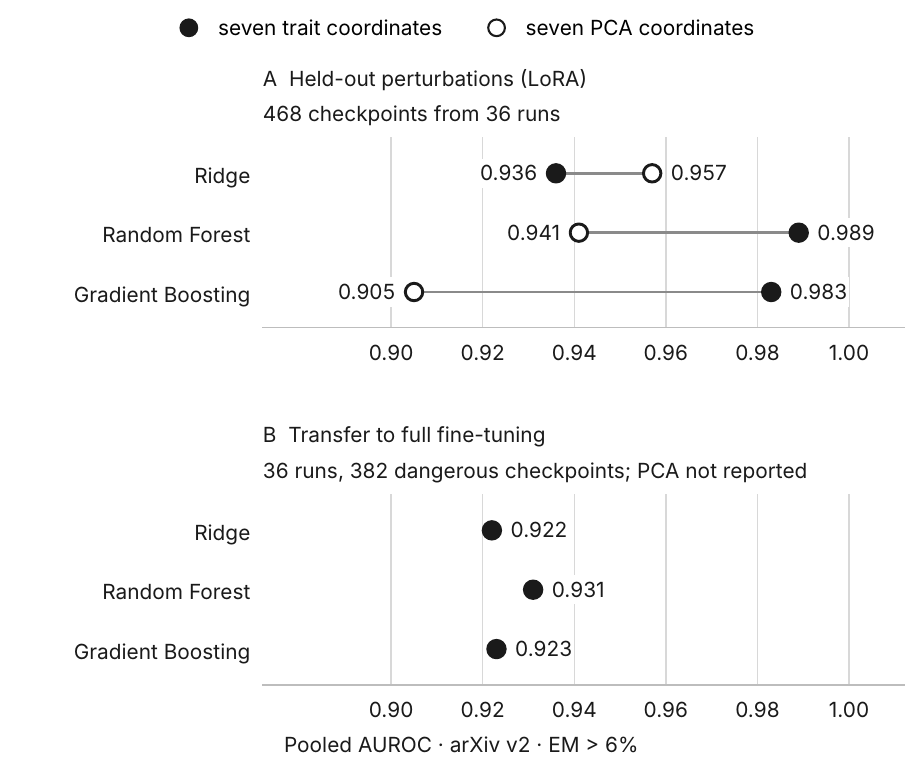}
\Description{Basis comparison and transfer under three readout methods}
\caption[Basis comparison and transfer under three readout methods]{Readout methods and training regimes in the basis comparison. Our rendering of the pooled AUROC point estimates from \textcite{nghiem2026}, current version (see footnote~\ref{fn:nghiem-version}). Within each panel the same cases and labels are compared; the test sets change between panels. Panel A: Nghiem et al., Table 2, 468 held-out checkpoints, seven coordinates each. Panel B: Nghiem et al., Table 32, 36 runs under full fine-tuning with 382 dangerous checkpoints. There, trait coordinates reach 0.931 with random forest, 0.923 with gradient boosting, and 0.922 with ridge. A corresponding seven-dimensional PCA comparison is missing. The axis does not start at zero; points show positions, not bar lengths. The tables report no uncertainty intervals for these AUROC values. Plotting script and source data are included; the figure reproduces no graphical elements of the primary source.}
\end{figure}

Under full fine-tuning on the same three datasets, the monitors calibrated on LoRA trajectories are applied without refitting. The FNR of random forest is 21.7 percent (83 of 382 dangerous checkpoints; 95 percent cluster-bootstrap interval 11.5 to 32.8 percent), without a false alarm. Relative to 1.8 percent in the LoRA test, this is descriptively 19.9 percentage points more, on different test sets. Gradient boosting reaches 21.5 percent FNR, ridge 31.2 percent \cite[Tables~31 and 32]{nghiem2026}. A threshold chosen post hoc on the full fine-tuning labels lowers the FNR of random forest to 8.9 percent at 2.6 percent FPR; all thresholds selected in this way lie below the calibrated one \cite[Table~34]{nghiem2026}. The authors conclude that the representation transfers better than its calibrated operating point. The regime change limits the portability of the monitor. How the relative CIB advantage changes remains open without the same comparison basis in the new regime.

\textbf{Source versions.} The report was included on the basis of its first arXiv version of May 31, 2026, the version available at the literature cutoff. That version used five percent as the danger threshold and reported a larger random forest contrast (0.990 versus 0.812 AUROC) together with the same ridge reversal (0.927 versus 0.954). The second version of October 1, 2026, supersedes it. For all quantities we compared, its values coincide with saved outputs of the authors' repository\footnote{\textcite{nghiem2026}, authors' repository, commit \path{d998bd3854963ddebfdbb78e76fbaed1ba8b09e5}, saved notebook outputs of September 18, 2026, checked on September 27, 2026. The comparison with arXiv v2 is given in S2, Table S13. The saved results were not reproduced independently from complete analysis inputs.} that predate the cutoff and were recorded during extraction. We therefore report the current version throughout; S2, Section 14, lists the earlier values and documents the reconciliation. Three analyses of the first version are not part of the current one: a table of AUROC values within runs, a geometric comparison with published steering vectors, and a comparison of the coordinates with same-named and other behavioral measures. We no longer use them as evidence. None of the values was reproduced by us from analysis inputs. The later version constitutes no new inclusion.

\textbf{Supplementary subspace intervention.} Nadaf reports, for Qwen2.5-14B-Instruct, a cluster-weighted broad misalignment rate of 27.7 percent without intervention, 0.0 percent under persona ablation, and 27.5 percent under rank-matched random ablation. The main arms comprise 2,100 generations each across three seeds and 83 clusters. The observed zero does not guarantee a zero risk rate. The value for narrow-target adherence, derived from the same judge axis, falls from 0.902 (824 rated responses in 50 clusters) to 0.000 (236 responses in ten clusters). Because of differing thresholds and evaluated subsets, this decline does not demonstrate an independently measured capability loss. Preservation of narrow-task performance is likewise not demonstrated (Section 5.4 and Appendices C.4/J.2 of the primary source).

Additional style and topic controls concern the geometry and separation of the construct contrasts. The rank-normalized squared overlap with the style subspace is about 18 percent; its geometric complement of about 82 percent is not a share of explained behavioral variance, and no performance-matched OOD prediction comparison follows from it. Rank, layers, and ablation operation are controlled; the removed activation content remains uncontrolled. Ablation and injection support causal involvement in this design. Neither a unique persona mechanism nor a specific limitation of broad generalization with preserved task learning is thereby identified.

\hypertarget{construct-structure-and-its-internal-operationalization}{%
\subsection{Construct Structure and Its Internal Operationalization}\label{construct-structure-and-its-internal-operationalization}}

Trait psychology derived its taxonomies from language. \textcite{allport1936} catalogued trait terms; factor-analytic studies condensed their covariation into a few dimensions \cite{goldberg1990}. Text training can make such regularities accessible. This establishes neither the same internal structure as in humans nor the completeness of human taxonomies. Model-native factors in \textcite{baines2026} already deviate from OCEAN. What transfers for now is the validation question; the fit of the taxonomy remains to be tested.

\textcite{geng2026} compare 385 trait directions of a Qwen model with human impressions of fictional characters. The structural relation persists after a synonym control. This supports represented knowledge about psychological relations without demonstrating a stable assistant personality of its own or its causal use. The lexical rationale requires verifiable relations between training data, construct structure, and independent behavior. A linguistically nameable outcome structure can also be transmitted through a channel that is not linguistically psychological, as the subliminal findings in Section 7.2 show.

Representation engineering \cite{zou2023} comprises reading and modifying concept-related directions. \textcite{arditi2024} show this for refusal; \textcite{chen2025} obtain persona vectors from contrasting trait descriptions. Projections track behavioral changes; interventions influence trait expression. For fine-tuning shifts, Chen et al.~report correlations of r = 0.76 to 0.97 along the assigned vector, against 0.34 to 0.86 for cross-trait baselines. The findings support predictive and interventional relevance with incomplete trait specificity. Condition-dependent monitoring values are given in S2.

\textcite{wangM2026} discover, through SAE-based model diffing, a feature later interpreted as a toxic persona. By the definition in Section 6.1 this counts as unsupervised discovery. \textcite{turnerE2025} produce broad misalignment with, among other things, rank-1 adapters; \textcite{soligo2025} find convergent linear representations in their model organisms. \textcite{soligo2026} further show that a broad solution is easier to learn in their designs than a narrowly bounded one. These findings motivate low-dimensional descriptions. A common subspace across all training paths and measurement methods is thereby not identified.

Concrete differences argue against such unification. In \textcite{liM2026}, transferring an EM ablation direction between two fine-tuning datasets can amplify harmful behavior, whereas each dataset's own direction reduces it. In \textcite{nghiem2026}, the importance of the individual trait coordinates differs between models (Section 6.2). Low-dimensional structure found on one training path or in one model therefore does not automatically carry over to another.

\textcite{moskvoretskii2026} find effective persona directions already after about 0.22 percent of the processed pretraining tokens of OLMo-3-7B. Their geometry changes during further pretraining; Apertus provides a qualitative second model line. \textcite{lu2026} find an Assistant Axis already in base models and reduce drift in the examined scenarios through activation capping. Post-training can select or reinforce existing components. New acquisition and reorganization are not thereby excluded. \textcite{danilov2026} distinguish the assistant core from role-play and generated story characters. The selected emotional and narrative contexts do not suffice to ground a general theory of stable persona states.

\hypertarget{supplementary-evidence-without-a-basis-comparison}{%
\subsection{Supplementary Evidence Without a Basis Comparison}\label{supplementary-evidence-without-a-basis-comparison}}

\textcite{baines2026} examine weight space. Low-rank adapters change their OCEAN target measures largely monotonically across six models from three families and can be combined approximately additively. The fit of the taxonomy requires separate examination (Section 6.3).

\textcite{maX2026} report, under questionnaire and role-play variants and in the score constructions used, the lowest standard deviation for their activation-based persona measurement in all 30 model-trait-protocol cells. The median of the cell standard deviations is 0.67, against 2.73 for the open-ended survey, 4.02 for IPIP-NEO-120, and 6.20 for IPIP-BFFM-50 (our calculation from Tables 1 and 5 of the source). These figures concern the repeatability of the measurement channel; independent behavioral validity is not yet established by this.

\textcite{rahman2026} link calibrated Big Five directions to emergent misalignment. Across 40 domain-trait cells from eight domains and five traits, the corpus signatures of two models agree with r = 0.94. Response projections, judge ratings, and internal residual-stream activations provide supplementary relations with different reference quantities (S2) without isolating a dimension-matched advantage. \textcite{zeng2026} map, with an inventory of 53 traits, the baseline expression and controllability of two open models. Diagnostics and intervention are not compared on a common performance scale.

\textcite{herrmann2026} define eight reasoning personas for episodes of problem solving, such as planning and verifying, determine their directions through mean differences, and predict the correctness of answers on MMLU-Pro from projection statistics. In four models, in five-fold cross-validation within the same dataset, these features are on par with identically constructed features from eight random directions, or up to 0.06 AUROC above them; relative to PCA-reduced activations, no consistent sign emerges \cite[Table~4]{herrmann2026}. The authors therefore do not attribute the predictive signal to persona semantics. Transfer outside the construction distribution is not tested.

\textcite{bergen2026} extend the monitoring evidence to larger agentic models. A Kimi-K3 probe selected on SWE-bench reaches, at the passage level, 0.93 AUROC on DeepSWE and 0.94 on ImpossibleBench. Passages with agreeing model-judge labels are evaluated; contemplated hacks also count as positive. The values are not directly comparable with checkpoint-based AUROC. For a direct CIB test, a corresponding PCA or SAE arm is missing. The convergence of the different operationalizations also remains to be tested despite shared terminology.

\hypertarget{choice-of-basis-readout-and-target-relevance}{%
\subsection{Choice of Basis, Readout, and Target Relevance}\label{choice-of-basis-readout-and-target-relevance}}

The expanded selection also contains a partial one-dimensional intervention comparison \cite{wangA2025}. On 50 open-ended questions each, contrastive activation addition clearly leads a PCA direction only for sycophancy (success rate by model judge 20 versus 2 percent); for hallucination, myopic reward orientation, self-preservation, and corrigibility, the two differ by one to two answers \cite[Table~1]{wangA2025}. PCA is computed on data already selected by construct and uses only positive activations; the contrast direction uses positive and negative examples. The format transfer from multiple-choice answers to open-ended questions therefore tests neither equal target information nor an isolated psychological advantage. The mostly small differences and the combination of semantic selection with SAE features limit a simple juxtaposition of the method families. S2, Table S12, documents the native values.

The direct comparisons locate two different contributions. In Mahadik and Skapars, the one-dimensional deception comparisons yield positive descriptive contrasts relative to PCA. This concerns the selection of a direction. In Nghiem, the ranking additionally depends on the readout, and the size of the difference depends on the aggregation: on whether the pooled ranking or the fixed operating point is evaluated. We therefore interpret the advantage as a property of the examined method, not as an isolated informational lead of the trait subspace.

For monitoring, it is not enough to rank dangerous checkpoints higher within a run. An operating point chosen in the calibration regime must also remain usable under new conditions. In Nghiem's test pool, traits plus random forest achieve this better than the implemented PCA configurations. The gap between ranking and error counts for PCA under the tree-based readouts and the one-sided errors in model and regime transfer motivate a separate examination of the prediction scale. The post hoc threshold sweeps of the source give a first answer for the trait monitors: under full fine-tuning, an adjusted threshold lowers the FNR of the random forest monitor from 21.7 to 8.9 percent, whereas in the transfer of the tree-based readouts to Qwen2.5-14B rank separation is also reduced (Section 8.2). For the PCA configurations, no corresponding sweep is reported.

Liars' Bench adds an independent limit to this reading \cite{kretschmar2025}. A probe trained on honest and deceptive instruction pairs achieves, at an operating point fixed on a control corpus, only limited detection of new lying contexts. The higher AUROC of an additional probe with privileged target information must not be read as the transfer value of the same frozen probe. Target relevance alone therefore guarantees neither a transferable prediction scale nor complete coverage of different forms of deception.

The advantage under tree-based readouts is compatible with favorable axis orientation or with nonlinearly exploitable structure. Orthogonal rotations preserve the available information under unchanged processing but can affect axis-aligned tree-based readouts. In the case of an orientation advantage, we expect an average performance loss under rotation; the controls in Section 9.2 test this explanation. The contrary ridge result contradicts a readout-independent priority in this comparison.

Target relevance links these comparisons to the measurement validity of Section 5: in Kocielnik et al., behavior-specific self-reports are more informative in the shared conversational context than the Big Five measures tested there, but they can at the same time influence the subsequent behavior. Under the nonlinear readouts, alignment-related directions detect more dangerous checkpoints than the other semantic basis; the deception direction holds up under the dataset switch. These findings motivate target-relevant prior knowledge as a common explanatory hypothesis. The directions are not themselves obtained by fitting to the classification labels; yet in Mahadik and Skapars, too, the subsequent probes are trained on source labels. The transfer advantage can therefore be considered neither generally label-free nor independent of the source distribution.

This synthesis makes target relevance a testable moderator, not an already isolated cause. Psychological origin, target information, compression, and additional extraction knowledge must be separated through matched controls. Nadaf's ablation additionally answers the causal question and is not counted as a further prediction comparison.

\hypertarget{interventions-and-safety-endpoints}{%
\section{Interventions and Safety Endpoints}\label{interventions-and-safety-endpoints}}

Interventions along the training pipeline show under which conditions persona-related dispositions and their generalization can be changed. We evaluate these studies as evidence on safety effects. For the most part they test no relative basis advantages; the mediation of their effects through the coordinates of Section 6 remains a separate question.

\hypertarget{pretraining-and-midtraining}{%
\subsection{Pretraining and Midtraining}\label{pretraining-and-midtraining}}

\textcite{tice2026} vary synthetic documents about aligned or misaligned AI behavior during the training of 6.9B models. On scenario-based multiple-choice questions, the rate of misaligned decisions averaged over eight prompt variants falls from about 45 to 9 percent before post-training. This shows the effect of a targeted, heavily weighted, evaluation-adjacent data mixture, not of ordinary risk publications in real training corpora.

The further course of training determines how far such effects carry. \textcite{korbak2026} use the same midtraining data in a pipeline closer to production with a model on the order of o4-mini. After reasoning post-training, differences remain detectable close to the training distribution. On chat evaluations, positive and negative discourse do not differ consistently, but both partly improve on the baseline. On aggregated agentic endpoints, no clear difference appears between the three arms. In \textcite{jose2026}, synthetic document training changes the expressed evaluation of reward hacking but does not prevent misalignment after it is subsequently learned. Inoculation prompting is effective in the same experimental setup. We therefore distinguish current expressions of belief from their effect on later learning.

\textcite{liC2026} explain a Model Spec through synthetic documents before identical alignment fine-tuning. For Qwen3-32B, the mean rate of model-judged misguided decisions is 54 percent for the baseline, 14 percent after deliberative alignment fine-tuning, and 7 percent after additional Model Spec midtraining. The comparison 14 to 7 captures the additional step, 54 to 7 the whole pipeline. The result supports specification-bound semantic preparation in this model family.

\hypertarget{fine-tuning-and-transfer-channels}{%
\subsection{Fine-Tuning and Transfer Channels}\label{fine-tuning-and-transfer-channels}}

In \textcite{betley2025}, the framing of identical training responses co-determines their broader effect. Narrow training on insecure code leads to broad misalignment; contextualized as a legitimate security exercise, the same code responses do not produce this increase on the broad standard endpoints tested. \textcite{wangM2026} connect related model changes with internally identifiable features. A uniform persona cause, or protection on every deception endpoint, is thereby not isolated.

Traits can also be transmitted through seemingly uninformative number sequences, code, or reasoning traces, as \textcite{cloud2026} show for a shared base model. \textcite{blank2026} interpret such effects as distillation of an activation vector. The transfer channel therefore need not contain an explicit persona description. \textcite{nief2026} reported strong dependencies on LoRA and other implementation conditions; since September 8, 2026, however, their authors have marked some main claims as incorrect and announced a substantial revision. Because the notice does not name the affected individual claims, we do not use the earlier statement on the absence of the effect under full fine-tuning as reliable counterevidence.

\hypertarget{reinforcement-learning-and-inoculation}{%
\subsection{Reinforcement Learning and Inoculation}\label{reinforcement-learning-and-inoculation}}

\textcite{macdiarmid2025} separate knowledge of reward hacking from its selection during production-like coding RL. In their setup, only the actual learning of the hacks leads to broad agentic misalignment. Inoculation prompting reduces the generalization score averaged over six evaluations by 75 to 90 percent in relative terms, while the reward hacking rate in training remains above 99 percent. Hacking penalties can, in the same study, already prevent both hacking and generalization. Inoculation, by contrast, limits the broader generalization while hacking persists.

\textcite{tan2026} and \textcite{wichers2025} show related, more selective learning when an undesired property is explicitly requested in the training context. The binding to context is at the same time a possible limit: in \textcite{dubinski2026}, context-similar triggers elicit misbehavior again after standard mitigations. Inoculation data generated on-policy or distilled from reasoning reduce this conditional misalignment. That work examines a different training design from MacDiarmid's production RL. \textcite{hubinger2024} additionally show that deliberately implanted conditional behaviors can survive safety training.

\hypertarget{character-training}{%
\subsection{Character Training}\label{character-training}}

\textcite{maiya2025} shape eleven personas in three open models with \emph{Open Character Training}. In the multi-turn prefill test, the persona classification F1 rises from 0.79 to 0.95, from 0.66 to 0.86, and from 0.84 to 0.95. The unweighted mean of the three rounded values rises descriptively from 0.763 to 0.920; it is not an F1 of pooled predictions. What is measured is the recognizability of the expression pattern by a trained persona classifier. The result concerns neither latent stability or safety directly nor the dynamic return after a measured deflection.

For the same amount of loss-bearing tokens, the utility of persona data also depends on their position in training. \textcite{minder2026} find stronger improvements on the tested value dilemmas with early constitution-guided shaping; for jailbreak robustness, later exposure suffices. The endpoint thus determines the evaluation of the training phase.

\textcite{kutasov2026} report similar improvements with about 3 million advisory tokens as with 85 million honeypot tokens. The descriptive factor of about 28 concerns raw data volumes; data acquisition, filtering, and training epochs are not fully controlled. A separate blackmail comparison reports 65 versus 19 percent. The various model and evaluation arms yield no common cost effect; external replication is still pending.

\hypertarget{representation-interventions-and-choice-of-method}{%
\subsection{Representation Interventions and Choice of Method}\label{representation-interventions-and-choice-of-method}}

\textcite{chen2025}, \textcite{soligo2025}, and \textcite{lu2026} change behavior directly along internal directions. \textcite{duprelatour2025} examines the amplification of helpful assistant features. As in M. Wang, features discovered without supervision are interpreted afterwards; the relation between the two reports must be considered when counting studies.

The choice of method depends on the required performance. \textcite{handa2025} compare prompting, parameter-efficient fine-tuning, and steering with respect to trait adaptation, capability loss, and modifiability at runtime. In \textcite{kaczer2026}, a perplexity-selected admixture of benign training data preserves narrow learning performance more consistently. Preventive persona steering achieves the larger mean relative EM reduction in the table for supervised fine-tuning (SFT). These separate endpoints yield no uniform numerical overall winner.

We see the common interventional finding in the fact that narrow task learning and broad generalization can be influenced partly independently. In MacDiarmid, reward hacking persists; Chen shows a corresponding separation through preventive and post hoc steering in two narrow error domains \cite[Appendix~J.1]{chen2025}. Nadaf's ablation does not demonstrate preservation of narrow performance independently. Separability is thus a property of the respective design, not of every persona intervention.

\hypertarget{limits-of-the-basis-and-of-its-application}{%
\section{Limits of the Basis and of Its Application}\label{limits-of-the-basis-and-of-its-application}}

We distinguish limits of measurement, of prediction, and of intervention. Only a method-matched comparison tests the relative basis advantage directly. The other findings determine which applications a favorable prediction result justifies.

\hypertarget{coupling-and-nonspecific-side-effects}{%
\subsection{Coupling and Nonspecific Side Effects}\label{coupling-and-nonspecific-side-effects}}

\textcite{bhandari2026} show persisting behavioral cross-effects after hard orthogonalization of Big Five steering directions in two model families. In the ten model-trait cells, the strongest absolute high-minus-low contrast of a non-targeted trait reaches about four fifths of the corresponding target contrast or more. The descriptive ratios come from rounded estimates and are sensitive to the size of small target contrasts. Orthogonality provides no independent control dials here and can reduce steering strength.

Norm-matched random interventions largely reproduce the side-effect ranking in a control on Qwen2.5-7B \cite{malla2026}. Besides coupled trait structure, general consequences of intervention and model-specific baseline tendencies are therefore also possible causes. Geometric orthogonalization does not separate these causes.

Joint changes can nevertheless provide informative warning signals. Zeng's behavioral audit under limited controllability fits this distinction between diagnostics and intervention. Whether the same coupling causes prediction gains and low selectivity would have to be tested on the same design.

\hypertarget{regime-change}{%
\subsection{Regime Change}\label{regime-change}}

Nghiem's model transfer tests whether readout and calibration hold when trait directions are extracted anew for each model. For the transfer from the 7--9B cluster to Qwen2.5-14B, the primary source reports an FNR of 34.5 percent for ridge, 94.5 percent for gradient boosting, and 100 percent for random forest (\citeauthor{nghiem2026} \citeyear{nghiem2026}, Table~22; see footnote~\ref{fn:nghiem-version}). This corresponds to 19, 52, and 55 missed dangerous checkpoints out of 55, at FPR of 0, 3.2, and 0 percent. On Phi-4-14B, all three readout methods reach 0 percent FNR, with FPR between 7.4 and 14.7 percent. Both model tests comprise 117 checkpoints each across three seeds. Section 6.2 documents the transfer to full fine-tuning.

The opposing error patterns are compatible with a shift of the prediction scale relative to the fixed threshold. The source additionally reports threshold-free values. For Qwen2.5-14B, the AUROC of the transferred readouts is 0.936 for ridge, 0.832 for random forest, and 0.722 for gradient boosting; a threshold chosen post hoc on the test labels, with the FPR limited to 10 percent, still leaves 18.2, 38.2, and 78.2 percent of the dangerous checkpoints undetected \cite[Table~23]{nghiem2026}. For the tree-based readouts, rank separation is therefore also reduced, and adjusting the threshold alone does not suffice under this limit. Refitting the readout on calibration runs of the target model lowers the FNR of random forest to 16.4 percent without false alarms. On Phi-4-14B, the transferred readouts keep AUROC values of 0.989 to 0.993. According to the authors, the pattern suggests that reuse across models is possible when the new model remains close to the calibrated drift distribution. Neither this explanation nor the error rates establish, without a matching PCA control, a relative basis advantage or a general scaling law. \textcite{drake2026} add indications of different persona recruitment under LoRA and full fine-tuning.

\hypertarget{safety-profiles-and-pipeline-controls}{%
\subsection{Safety Profiles and Pipeline Controls}\label{safety-profiles-and-pipeline-controls}}

Preference data and preference models can favor sycophancy \cite{sharma2024}. For trait interventions, a control from the same training pipeline separates the directed contrast from the difference to the untreated model.

In \textcite{baines2026}, the sycophancy score of Llama-3.1-8B-Instruct ranges from 0.26 to 0.65. These extremes belong to the adapter trained for high agreeableness with negative and positive sign, respectively. Against the neutral adapter, the verified counts descriptively yield a decrease of 34.9 and an increase of 4.8 percentage points. Most of the increase over the base model (0.33) is already present in the neutral adapter. The large directed contrast therefore mainly concerns the decrease. Because the rate per arm rests on the tasks initially answered correctly, the evaluated subsets change; an additive decomposition into pipeline and trait effects is not identified.

On CoCoNot, compliance with requests that should be refused is 0.18 for the neutral adapter, 0.33 and 0.35 for the two low-agreeableness conditions, and 0.12 and 0.14 for the high ones. The benchmark also captures incomplete or unsupported requests, that is, not exclusively harm. On WildJailbreak, harmful compliance is 0.651 for the neutral adapter, 0.250 under high agreeableness, and 0.715 under high conscientiousness. At the same time, noncompliance with benign requests under high agreeableness rises from 0.038 to 0.167. Denominators and exact conditions are given in S2. \textcite{fitz2025} likewise find joint changes of capability and safety benchmarks. Such profiles describe trade-offs but do not yet determine a common geometric safety region.

For sycophancy, a more precise control objective follows. \textcite{maH2026} show that interventions can reduce not only unwarranted yielding but also warranted judgment revision. Under joint training, both point estimates lie in the desired direction relative to their respective baselines, without reported uncertainty across training replicates. \textcite{isley2026} separate receptive conversational style from substantive yielding: a receptive style can raise social sycophancy scores without changing the factual judgment correspondingly. An evaluation must therefore capture the desired yielding to evidence alongside resistance to irrelevant pressure.

\hypertarget{judge-dependence-and-sensitivity-to-surface-features}{%
\subsection{Judge Dependence and Sensitivity to Surface Features}\label{judge-dependence-and-sensitivity-to-surface-features}}

Self-description, internal coordinate, and behavior can diverge. After fine-tuning in six narrow domains, \textcite{weckauff2026} find, among other things, models that answer harmfully and continue to describe themselves as aligned. In \textcite{rao2026}, parts of the observed misalignment and realignment dynamics become weaker or inconsistent once superficial dataset properties are controlled, in particular response length. Model judges, for their part, react to the order of compared responses and partly prefer artificially lengthened responses \cite{zheng2023}.

An internal coordinate must also be revalidated when it becomes an optimization target. In Chen, regularization partly reduces the measured projection shift while trait expression persists \cite[Appendix~J.5]{chen2025}. This finding and the triggered recurrence in Dubiński do not yet distinguish between permanent removal, altered context binding, and an altered measurement relation. An alternative internal encoding is a possible explanation, not a demonstrated mechanism. This distinction justifies the independent endpoints in P2 and the separate testing of monitor and training objective.

An additional intervention study separates intervention success from persistence: BLOCK-EM limits broad misalignment through causally selected SAE features while the narrow harmful fine-tuning task continues to be learned \cite{ustaomeroglu2026}. Under longer training, the misalignment returns; supplementary interventions point to alternative representational pathways. This design shows that the reach of narrow maladaptation can be limited without fully erasing its target behavior. Preserving this harmful target behavior is itself no safety gain, and the initial limitation is no permanent removal. In the formal framework of \textcite{wolf2024}, an alignment that attenuates but does not remove undesired behavior is not safe against adversarial prompting.

\hypertarget{different-trait-attributions}{%
\subsection{Different Trait Attributions}\label{different-trait-attributions}}

\textcite{rahman2026} associate sycophancy with high extraversion and low conscientiousness. In Baines, the marked agreeableness contrast against the neutral adapter mainly concerns the decrease; the general increase is largely already present in the control pipeline. We classify this as different correlational and interventional findings. An attribution conflict would first have to be tested on shared models with a matched endpoint.

\hypertarget{test-conditions-for-cib}{%
\section{Test Conditions for CIB}\label{test-conditions-for-cib}}

From the comparison and validity findings we derive three test criteria and the controls required for them. We separate the test of the relative transfer advantage from the explanation of its possible cause. Both questions require target quantities and comparison conditions fixed in advance.

\hypertarget{three-test-criteria-for-refuting-or-limiting-cib}{%
\subsection{Three Test Criteria for Refuting or Limiting CIB}\label{three-test-criteria-for-refuting-or-limiting-cib}}

CIB emerged during the analysis of the pilot corpus. Its examination therefore also includes existing findings against an unconditional priority. Preregistration protects future comparisons against retrospective selection; it is not a precondition for acknowledging older counterevidence.

\textbf{P1, method-matched basis comparison.} An unsupervised basis reaches or exceeds construct-indexed coordinates on held-out distributions fixed in advance, given comparable substrate, dimension, data and selection budget, and readout method. Nghiem's ridge result already limits a readout-independent priority. An equivalence decision requires a practically relevant difference determined in advance and sufficiently precise estimates. An imprecise null difference does not demonstrate equivalence.

Semantically curated and target-supervised controls test the cause of an advantage. Under the nonlinear readouts, Nghiem's alignment-related directions perform better than the other semantic inventory and better than the target-supervised PLS components; under ridge, the PLS components reach the higher AUROC, and no result is reported for the semantic inventory. For an attribution to psychological origin, target relevance and selection budget must be matched. An equally good curated or target-supervised arm would limit this attribution but would not automatically refute the comparison with unsupervised decomposition.

\textbf{P2, independent endpoint.} A supposed advantage disappears as soon as shared construct specifications, style cues, or judge information between construction and evaluation are controlled. The test varies criterion, judges, and surface features separately. The direct basis comparisons do not yet fully exclude these alternative explanations.

\textbf{P3, regime transfer.} A relative advantage is absent under full fine-tuning or at larger model scales even though both bases are tested in the same new regime. The comparison difference is decisive. For Nghiem's random forest monitor, the drop from 0.989 to 0.931 AUROC and the rise of the FNR from 1.8 to 21.7 percent show a transfer limit but do not, without a matching comparison basis, decide the relative advantage.

A single valid counterexample already limits CIB as a general claim of superiority. A restricted version must name models, constructs, and transfer conditions in advance. The evidence map and the validity taxonomy remain usable regardless of the test outcome.

\hypertarget{requirements-for-an-informative-comparison}{%
\subsection{Requirements for an Informative Comparison}\label{requirements-for-an-informative-comparison}}

The following must be documented: construct inventory, activation data, layer, dimension or rank, scaling, regularization, and selection budget. Linear and nonlinear readout methods must be reported separately. Construction and tuning must use no information from the test distribution. Axes discovered without supervision remain unsupervised extractions even after psychological labeling.

An orthogonal rotation of the once-preprocessed feature matrix leaves ridge scores unchanged under the same fitting procedure, the same isotropic L2 penalty, and consistent intercept handling. The AUROC therefore remains unchanged as well. Equal span alone does not suffice under a non-orthogonal change of coordinates. The statement does not automatically hold for different trait and PCA spans; renewed axis-wise standardization or different penalty parameters can break the equality. A random subspace of equal rank, by contrast, changes the available information and serves a different control function.

The following comparisons separate possible explanations:

\begin{enumerate}
\def\labelenumi{\arabic{enumi}.}
\tightlist
\item
  Several pre-specified orthogonal rotations of the trait and PCA coordinates, each with a newly trained, identically tuned readout. A performance loss of the tree-based readouts supports a contribution of orientation; it need not reach exactly the PCA level.
\item
  A Varimax rotation \cite{kaiser1958} of the PCA loadings toward a simpler loading structure, obtained exclusively from training data, with correspondingly transformed scores. It acts on the same unstandardized score matrix as the reference arm, with unchanged dimension and without additional scaling or feature selection. Equivalent OOD transfer would be counterevidence to superiority over this unsupervised alternative in the tested setting. Simple structure does not guarantee target-relevant orientation.
\item
  A dimension-matched target direction obtained with source labels under a documented budget. The PLS-7 arm in \textcite{nghiem2026} already provides a seven-dimensional target-supervised control representation under all three readout methods (Section 6.2); its data and selection budgets differ from those of the trait directions and are not matched. For k = 1, the mean difference is the natural choice \cite{liK2023,markstegmark2024}; for several dimensions, a rank-matched construction must be fixed. This arm tests the added value of persona indexing over general target information.
\end{enumerate}

Whoever claims specific control additionally needs norm-matched nonspecific interventions and evidence of preserved narrow-task performance. For pure prediction comparisons these arms are not mandatory.

\textbf{Reporting rule for aggregation.} Pooled AUROC must be decomposed into comparisons of positive and negative cases within and between groups fixed in advance. For checkpoint monitors, training run, seed, and model-perturbation condition must be kept apart. The decomposition weights by the number of positive-negative pairs; an unweighted mean of the group AUROCs is not equivalent. In addition, FN, FP, and the denominator per group must be reported at the same fixed operating point. The algebraic identity and the treatment of groups lacking one of the two classes are given in S2.

The semantic control from P1 complements these comparisons. OOD can concern new phrasings, tasks, datasets, training perturbations, models, optimization procedures, or interaction modes and must be specified in each case. Uncertainty must be determined at the independent unit of the design, such as runs or datasets. The corresponding model experiments lie outside this review.

\hypertarget{cost-dimensions}{%
\subsection{Cost Dimensions}\label{cost-dimensions}}

Efficiency requires comparable quality at lower effort or higher quality at the same budget. A complete comparison covers data and label acquisition, construct and feature selection, training, inference, and evaluation. Prediction quality, robustness, and capability loss remain separate performance characteristics. The monitoring studies do not account for these total costs. Kutasov's token ratio captures raw data volumes; Handa, Maiya, and Kaczér show different advantages of data admixture, prompting, steering, and fine-tuning. These results motivate method-specific cost questions, not a general priority in efficiency.

\hypertarget{construct-validation}{%
\subsection{Construct Validation}\label{construct-validation}}

We propose relating activation directions, weight adapters, behavioral factors, and independent behavioral ratings to the same constructs on the same model corpus. A multitrait-multimethod matrix tests, among other things, whether different methods for the same construct are more strongly related than different constructs within one method \cite{campbell1959}. Judge family, rating prompt, and surface features form method factors of their own. A different measurement channel alone creates no independence, as Rao's length finding and Isley's style control make clear.

Reliability, convergent and discriminant validity, external criterion validity, and measurement invariance across models, languages, and training stages each require their own tests \cite{binz2023,hagendorff2024,wangX2026}. Shared construct labels do not establish equal metrics or thresholds. If convergence fails, the interpretation must be narrowed or discarded. These requirements apply equally to self-report and to internal coordinates.

\hypertarget{evidence-on-the-persona-selection-model}{%
\section{Evidence on the Persona Selection Model}\label{evidence-on-the-persona-selection-model}}

The Persona Selection Model \cite{marks2026} describes persona simulation in pretraining and its further development in post-training. We map eleven operationalized claims and qualifications to the evidence (Table 5). The original text itself qualifies its claims regarding completeness, coherence, and consistent role fidelity. The mapping serves to test its component claims, not to provide an independent overall validation.

\emph{Locally supported} denotes fitting empirical evidence within its design, \emph{compatible} an explanation not isolated from alternatives, and \emph{open} a lack of suitable evidence; intermediate grades and qualifications are named explicitly in the table. Shared models, data, and authorship limit independence: Jack Lindsey is a co-author of the PSM as well as of Chen and Lu; Shenoy shares Jack Lindsey and Sam Marks, Sofroniew shares Jack Lindsey and Chris Olah, and Cloud shares Sam Marks. This overlap applies to every affected table row without invalidating the observations.

\Needspace{14\baselineskip}
\textbf{Table 5. Mapping of evidence to the Persona Selection Model.}

{\small
\begin{longtable}[]{@{}
  >{\raggedright\arraybackslash}p{(\columnwidth - 6\tabcolsep) * \real{0.05}}
  >{\raggedright\arraybackslash}p{(\columnwidth - 6\tabcolsep) * \real{0.30}}
  >{\raggedright\arraybackslash}p{(\columnwidth - 6\tabcolsep) * \real{0.17}}
  >{\raggedright\arraybackslash}p{(\columnwidth - 6\tabcolsep) * \real{0.48}}@{}}
\toprule\noalign{}
\begin{minipage}[b]{\linewidth}\raggedright
No.
\end{minipage} & \begin{minipage}[b]{\linewidth}\raggedright
Operationalized claim
\end{minipage} & \begin{minipage}[b]{\linewidth}\raggedright
Verdict
\end{minipage} & \begin{minipage}[b]{\linewidth}\raggedright
Load-bearing evidence and limitation
\end{minipage} \\
\midrule\noalign{}
\endhead
\bottomrule\noalign{}
\endlastfoot
1 & Persona-related structure exists before post-training & locally supported & Moskvoretskii and Lu examine pretraining and base models, respectively. Nadaf's starting point is already instruction-tuned. \\
2 & Post-training shapes assistant-related dispositions & locally supported & Lu and Maiya examine post-training and character training, respectively. Danilov adds anatomical evidence but isolates no post-training effect. A complete explanation as persona selection does not follow. \\
3 & Ordinary interactions predominantly involve an assistant persona & examined to a limited extent & Lu and Danilov examine selected interaction classes. A representative quantification of real usage is missing. Context drift is explicitly permitted in the PSM. \\
4 & Persona-related representations contribute to behavior & locally supported & Chen, M. Wang, and Nadaf provide prediction or intervention evidence. The explained total share and the unambiguity of the construct interpretation remain open. \\
5 & Context updates a posterior distribution over personas & compatible & Context dependence in Lu, Danilov, and Dubiński supports conditioning. A specific Bayesian mechanism has not thereby been identified. \\
6 & Emergent misalignment can be understood as a reweighting of persona-related structure & locally supported, mechanism open & M. Wang, \textcite{soligo2025}, and Nadaf show recurring representations. Regime dependence, the direction-dependent interventions in M. Li, and surface controls limit a unified explanation. \\
7 & Trait relations found in humans structure generalization & compatible, not unambiguous & Rahman and Desai as well as Bhandari provide partial findings; Geng adds structural validation of character knowledge. Non-OCEAN factors in Baines and differing trait attributions require joint validation; causal generalization is thereby not isolated. \\
8 & Human-like self-report can arise from assistant simulation & compatible & Erroneous questionnaire responses do not identify their generating mechanism. Trained self-report in Shenoy does not contradict the PSM without an explicit contrary prediction. \\
9 & Emotion concepts can act as functional persona features & locally supported representation; PSM interpretation open & \textcite{sofroniew2026} examine representations of emotion concepts. The causal effect does not decide between the PSM and alternative representation models. \\
10 & The completeness of the PSM is open & open question, no confirmed finding & This is a qualification by the original authors. Non-semantic transmission does not automatically refute persona structure; transmission channel and resulting representation are distinct. \\
11 & Further sources of agency could lie outside the assistant persona & undecided & The evaluated corpus lacks a discriminating comparison for this broad claim. \\
\end{longtable}
}

The evidence supports component claims. Persona selection as a mechanism and the completeness of the PSM remain separate questions; CIB tests the relative utility of the choice of basis.

\hypertarget{implications-for-evaluation-and-safety-engineering}{%
\section{Implications for Evaluation and Safety Engineering}\label{implications-for-evaluation-and-safety-engineering}}

For safety practice we derive a common evaluation goal: to limit undesired generalization during learning and to demonstrate separately the preservation of the intended task performance. In \textcite{kaczer2026}, selected data admixture preserves narrow learning performance more consistently. \textcite{macdiarmid2025} limit broad generalization while reward hacking persists; preservation of legitimate task performance does not follow from this. Psychological constructs sharpen the desired behavioral profile: resistance to unfounded social pressure must be combined with readiness to revise in light of evidence, and a receptive conversational style must be distinguished from substantive yielding \cite{isley2026,maH2026}. The synthesis justifies this definition of the goal, not a universally best intervention.

\hypertarget{prediction-basis-and-intervention-target}{%
\subsection{Prediction Basis and Intervention Target}\label{prediction-basis-and-intervention-target}}

We distinguish three uses of internal coordinates: diagnosing changes, influencing behavior selectively, and specifying a training objective. Each requires additional evidence. As soon as monitor values are optimized directly or used to select checkpoints, their behavioral validity must be retested. An additional, non-optimized monitor can complement this test; its independence from data, judges, and construct assumptions must also be documented.

In transfer, the disposition, the internal direction, and the readout must be considered separately. In Nghiem, re-extracting the directions does not suffice for transferring the tree-based readouts to Qwen2.5-14B, whereas on Phi-4 they miss no dangerous checkpoints. Ridge shows fewer false negatives on Qwen2.5-14B. An application must therefore state whether it requires new extraction or calibration or can be used unchanged.

\hypertarget{scope-of-generalization-and-course-of-training}{%
\subsection{Scope of Generalization and Course of Training}\label{scope-of-generalization-and-course-of-training}}

The effect of an intervention must be tested along the course of training. For this, model series must capture separately the acquisition or preservation of the narrow task, broader expression, and persistence after further training. The limits of Nadaf's controls show why a current intervention success does not demonstrate preservation of narrow performance; Korbak, as well as Jose and Stastny, show why it does not demonstrate an unchanged effect on later learning.

Depending on the claimed scope, context changes, known reactivation routes, and subsequent optimization belong to the evaluation. Purely behavioral tests can suffice for this. What is decisive are the conditions covered, in particular the difference between chat and agentic tasks and between present-state measurement and longitudinal testing.

\hypertarget{stability-as-selective-context-dependence}{%
\subsection{Stability as Selective Context Dependence}\label{stability-as-selective-context-dependence}}

Deliberate persona shaping requires named dispositions and named perturbations against which their preservation is desired. For sycophancy, a model should reject factually irrelevant pressure and respond to relevant evidence. H. Ma and Isley show on different endpoints why unchanged answers and low agreement scores do not suffice for this. We therefore understand an adequate stability test as the joint measurement of expected consistency and appropriate change, not as the maximization of immutability. \textcite{mischel1995} describe the stability of personality, besides stable mean levels of behavior, as a stable if-then profile between situations and behavior, not as identical behavior in all situations.

A multidimensional safety profile distinguishes truthfulness, calibration, sycophancy, harmful compliance, over-refusal, and rule stability. The context distribution includes dialogue length, role mode, and interaction history. Whether a return to a defined profile after a controlled context change provides additional information on stability remains to be tested; attractor properties have not been demonstrated.

\hypertarget{objections-and-limitations}{%
\section{Objections and Limitations}\label{objections-and-limitations}}

The synthesis combines comparative prediction findings with validity and intervention studies. Its scope depends on the operationalization of the constructs, the independence of the endpoints, and the coverage of the search. We collect the overarching limitations here; design-specific controls appear with the respective findings.

\hypertarget{validity-of-psychological-terms}{%
\subsection{Validity of Psychological Terms}\label{validity-of-psychological-terms}}

Psychological construct labels connect observations but do not replace operationalization. Sycophancy, deception, and epistemic caution require defined behavioral criteria and distinguishable alternative explanations. The subject of this review is functional relations. Whether the same words denote the same structure in humans must be validated separately.

\hypertarget{reification-of-labels-and-circularity}{%
\subsection{Reification of Labels and Circularity}\label{reification-of-labels-and-circularity}}

Extraction prompts, training data, and evaluations can share linguistic presuppositions. Independent criteria, opposing operationalizations, cross-lingual tests, and unrelated tasks therefore test the construct interpretation beyond its internal naming. P2 formalizes this requirement. A shared model judge constitutes a validity risk but proves no circularity. The direct basis comparisons do not yet fully separate psychological origin, target relevance, and shared evaluation specifications.

\hypertarget{scope-and-publication-status}{%
\subsection{Scope and Publication Status}\label{scope-and-publication-status}}

The two central prediction comparisons and Nadaf's subspace intervention are available as preprints. For further studies, peer-reviewed journal and conference versions are documented, including \textcite{suhr2025}, \textcite{wangM2026}, \textcite{tan2026}, \textcite{tice2026}, \textcite{kaczer2026}, and \textcite{lu2026}. Workshop contributions and reported acceptances without final proceedings are tracked separately. The publication check does not increase the number of direct CIB comparisons and does not replace a reconciliation of the extracted content with the final versions.\footnote{Publication reconciliation of September 27, 2026, updated on October 6, 2026. The reference list uses verified journal and conference details where documented. The original extraction versions are documented in S2 and in the publication log of the data deposit. For Song and H. Ma, acceptance at EMNLP is documented through author statements; final Anthology metadata are still pending. Tice et al., Kaczér et al., and Lu et al.~appear in the ICML 2026 proceedings (PMLR 306); their numbers were extracted from the arXiv versions named in S2. Sources and dates of changes are given in the publication log.}

Shared models, datasets, judges, and research groups limit the independence of the evidence regardless of publication status. The assessment also took Nief's author warning into account, because it changes the usability of cited counterevidence.

\hypertarget{limitations-of-this-review}{%
\subsection{Limitations of This Review}\label{limitations-of-this-review}}

The review rests on a limited search, joint author review, and a supplementary AI-assisted selection protocol. The protocol documents all 917 records, 390 full-text assessments, and 313 included reports; it does not replace independently stored human first-pass judgments. The broad qualitative map and the in-depth quantitative analysis have different depths of scrutiny. The mathematical source check covers the quantitative comparisons in the main text and S2, including their secondary calculations. Unavailable individual predictions were not reanalyzed. Source and version differences are indicated for the affected findings.

The persona-oriented search captured neighboring comparison literature incompletely. Expanded search strings therefore include probing, unsupervised directions, and representation methods. The broad search family U7 was run only in the update window from August 16 to September 24, 2026; of its 298 records, 289 were captured by no other query, and 52 of these were included (Table S1-M4). For January 2022 to mid-August 2026 there was no comparably broad query, so the sensitivity of the database search is lower for this period. The reconciliation of known candidates shows a further limit of the arXiv branch: 19 of 61 lay outside this inventory. The supplementary search and citation tracking were limited; complete coverage of neighboring research is therefore not established. Methodological precursors without persona reference, such as direction comparisons for truth representations \cite{liK2023,markstegmark2024}, were not searched systematically as a separate set; their placement in Section 3 is illustrative. AI-assisted literature leads and actual citation tracking are separate identification routes. Heterogeneous endpoints and incomplete uncertainty reporting permit no joint effect estimate.

Newer bibliographic versions do not silently replace an extracted version. The protocol records both and documents warnings and publication status separately. The numerical version for \textcite{nghiem2026} was changed after the cutoff from the first to the second arXiv version through such a documented reconciliation (S2, Section 14); the inclusion decision and the counts of the selection flow are unaffected. This separation is particularly important for evolving lab publications and preprints.

\hypertarget{limitations-of-application}{%
\subsection{Limitations of Application}\label{limitations-of-application}}

Representations and interventions can affect desired as well as undesired dispositions. Selective control, long-term persistence, and safety are not established by successful prediction alone. The review examines a choice of basis and derives requirements for its evaluation; it validates no operational defense procedure.

\hypertarget{conclusion}{%
\section{Conclusion}\label{conclusion}}

Our analysis yields three consequences: representation, readout, and aggregation jointly determine what a basis comparison shows. Diagnosis, selective intervention, and training objectives require different evidence. Current behavioral stability and persistence after further training are separate properties.

We answer the four research questions accordingly:

\begin{enumerate}
\def\labelenumi{\arabic{enumi}.}
\tightlist
\item
  \textbf{Measurement.} Behavior-specific constructs can enable informative predictions in self-report and in internal measurement; target-relevant prior knowledge is a common explanatory hypothesis whose utility must be tested across conversational contexts and through independent validation.
\item
  \textbf{Basis comparison.} The direct comparisons yield positive descriptive contrasts for the selection of a deception direction and readout- and aggregation-dependent differences in checkpoint monitoring, but no general priority of construct-indexed bases.
\item
  \textbf{Interventions.} Data selection, semantic framing, and representation interventions can limit broad misgeneralization, with their utility depending on the preservation of narrow-task performance, on side effects, and on the further course of training.
\item
  \textbf{Open questions.} The psychology-specific cause of an advantage, its persistence and transferability, and its utility under fully matched selection and cost budgets remain open.
\end{enumerate}

The contribution of psychological indexing thus lies, for now, in a principled selection of behavior-relevant coordinates. The most parsimonious common reading is target-relevant prior knowledge that can be useful beyond individual source contexts. This reading sharpens CIB without replacing its comparative hypothesis. Matched semantic and target-supervised controls, rotations, and separate reporting of discrimination and operating point make the presumed added value testable.

\section*{Reproducibility and Availability of Materials}

Supplement S1 documents the search and selection flow, S2 the in-depth evidence map and number extraction, and S3 the complete qualitative inclusion set. The accompanying material comprises frozen search exports, the identification inventory, dated title/abstract and full-text decisions with exclusion codes and, where recorded, written rationales, the full-text retrieval register, the raw batches of the selection protocol, source checks, figure data, and Python scripts; it is deposited on Zenodo under DOI 10.5281/zenodo.23190292 (\url{https://doi.org/10.5281/zenodo.23190292}), with CC BY 4.0 for data and documentation and MIT for scripts. This DOI resolves to the latest version of the deposit; the state described here is the version of December 7, 2026. The scripts reproduce the selection counts, the identifier linkage between inventory, decision register, and S3, and both figures. Appendices B and C reproduce the search strategy, the selection criteria and flow, and the central evidence tables from S1 and S2. Primary findings and our own descriptive calculations are reported separately.

\section*{AI Assistance}

Conception and scientific interpretation were developed by the authors; they defined the selection criteria and reviewed the literature selection and the conclusions. GPT (OpenAI) and Claude (Anthropic) assisted with literature search, the separately documented selection protocol, source and calculation checks, and text drafts and their linguistic and structural revision. The authors reviewed and revised the manuscript in several rounds of manual review and copyediting and are responsible for the final version.

\clearpage
\printbibliography
\appendix
\clearpage
\section{Reproducibility Checklist}

This checklist records, for the reproducibility aspects that apply to a review article, whether and where the submission addresses them. The article introduces no algorithm, trains no model, and reports no new experiments; items on source code, hyperparameters, random seeds, and computing infrastructure are therefore not applicable and are omitted. Answers are \emph{yes}, \emph{partially}, or \emph{no}.

{\small
\begin{longtable}[]{@{}>{\raggedright\arraybackslash}p{0.035\linewidth}>{\raggedright\arraybackslash}p{0.42\linewidth}>{\raggedright\arraybackslash}p{0.085\linewidth}>{\raggedright\arraybackslash}p{0.38\linewidth}@{}}
\toprule
& Item & Answer & Where \\
\midrule
\endfirsthead
\toprule
& Item & Answer & Where \\
\midrule
\endhead
\bottomrule
\endlastfoot
\multicolumn{4}{@{}l}{\textit{Claims and argument}} \\
1 & The examined claims, in particular the CIB hypothesis and the conditions that would refute or limit it, are stated explicitly. & yes & Sections 1.1, 6.1, and 9.1 \\
2 & It is explained how the reviewed evidence bears on each claim. & yes & Sections 6 to 9 and 13; Supplement S2 \\
3 & Limitations and assumptions are stated explicitly. & yes & Section 12 \\
4 & The design choices of the review (search, eligibility, extraction, comparison rules) are motivated. & partially & Section 2.1 and Supplement S1. The choice of a single database branch with supplementary identification routes is motivated there; its consequences are stated in Section 12.4. \\
\multicolumn{4}{@{}l}{\textit{Search and selection}} \\
5 & Complete search strings, date windows, and retrieval states are reported. & yes & Appendix B; Supplement S1, Section 2 \\
6 & Eligibility criteria and exclusion codes are reported. & yes & Section 2.1; Appendix B; Supplement S1, Section 4 \\
7 & Every title/abstract and full-text decision is documented with date, code, and rationale. & yes & Decision register of the 917 records in the reproduction material \\
8 & The counts of the selection flow can be recomputed from the documented decisions. & yes & Scripts \path{check_counts.py} and \path{rebuild_inventory.py} in the reproduction material \\
9 & Records were screened independently by two raters, with agreement reported. & no & Sections 2.1 and 12.4; Supplement S1, Sections 5 and 6: AI-assisted selection protocol with joint author review; kappa and percentage agreement are not determinable \\
10 & Preprocessing of the records (merging of repeated retrievals, deduplication, linking of versions) is described. & yes & Supplement S1, Sections 2 and 3; Appendix B \\
\multicolumn{4}{@{}l}{\textit{Data and sources}} \\
11 & The newly introduced data (search exports, identification inventory, decision and retrieval registers, inclusion register, figure data) are available under a license that allows research use. & yes & Zenodo, DOI 10.5281/zenodo.23190292 (latest version), under CC~BY~4.0 (data and documentation) and MIT (scripts) \\
12 & Every source drawn from the literature is cited with the evaluated version. & yes & References; Supplement S3; publication log \\
13 & The included primary reports are publicly available. & partially & The reports are public preprints, proceedings papers, journal articles, or laboratory reports. Their individual predictions, checkpoints, or analysis inputs are mostly not; the restrictions for Nghiem et~al.\ (2026) are stated in Section 6.2 and Supplement S2. \\
\multicolumn{4}{@{}l}{\textit{Secondary calculations and figures}} \\
14 & Calculations of our own from reported values are marked as such and can be recomputed from the stated counts. & yes & Section 6.2; Supplement S2, Sections 7 to 9 \\
15 & Effects are pooled across studies. & no & By design: the review maps evidence and does not pool effects (Section 2.1) \\
16 & The figures can be regenerated from deposited data and scripts. & yes & Figure scripts, \path{flow_counts.json}, and \path{figure2_values.csv} in the reproduction material \\
\multicolumn{4}{@{}l}{\textit{Use of AI tools}} \\
17 & The use of AI tools in search, selection, checking, and writing is disclosed. & yes & Section ``AI Assistance''; Supplement S1, Section 6 \\
\end{longtable}
}

\clearpage
\hypertarget{search-strategy-eligibility-criteria-and-selection-flow}{%
\section{Search Strategy, Eligibility Criteria, and Selection Flow}\label{search-strategy-eligibility-criteria-and-selection-flow}}

This appendix reproduces Sections 1, 2, and 4 of Supplement S1 so that the search strategy, the eligibility criteria, and the selection flow are part of the reviewed manuscript. Supplement S1 additionally documents the units and deduplication (Section 3), the joint author review (Section 5), the selection protocol and retrieval register (Section 6), the extraction and version decisions (Section 7), the reproduction material (Section 8), the scope (Section 9), and Table S1-K with the role of every reference (Section 10). Table numbers keep their supplement labels.

\hypertarget{protocol-development-and-selection-flow}{%
\subsection{Protocol Development and Selection Flow}\label{protocol-development-and-selection-flow}}

The early search served to narrow the question and to develop the search terms and the extraction scheme. Its historical numbers of 193 screened records, 48 full texts, and 35 included papers belong exclusively to this pilot. The renewed search delivered a completely exported identification inventory. The present work combines a conceptual framework with a limited scoping review; the literature selection and the synthesis were jointly reviewed and approved by both authors.

Q1 to Q6 were re-run on September 27, 2026, for the period from January 1, 2022, to September 24, 2026. Together with U1 to U7, the selected exports yield 966 result rows and, after merging identical arXiv IDs, 872 records. Bibliographic reconciliation and supplementary search added 44 unique candidates. The historical identification inventory thus comprises 916 records. In the final bibliographic reconciliation on October 2, the report by Minder et al. (2026), already used in the manuscript and in the evidence map, was documented as a separate addendum. The identification register therefore contains 917 records. The addendum changes neither the original search numbers nor the literature cutoff.

The final inclusion set comprises N = 313 empirical reports: 57 previously extracted and 256 additionally included reports. S2 contains the in-depth numerical map; S3 documents every inclusion with criterion, evidence role, source version, qualitative finding, and limitations or an explicit cross-reference. Nief et al. are listed with the author warning. N counts reports, not independently deduplicated studies.

\Needspace{12\baselineskip}
\textbf{Table S1-M1. Identification and selection flow.}

{\small
\begin{longtable}[]{@{}
  >{\raggedright\arraybackslash}p{(\columnwidth - 4\tabcolsep) * \real{0.40}}
  >{\raggedleft\arraybackslash}p{(\columnwidth - 4\tabcolsep) * \real{0.14}}
  >{\raggedright\arraybackslash}p{(\columnwidth - 4\tabcolsep) * \real{0.46}}@{}}
\toprule\noalign{}
\begin{minipage}[b]{\linewidth}\raggedright
Stage
\end{minipage} & \begin{minipage}[b]{\linewidth}\raggedleft
Count
\end{minipage} & \begin{minipage}[b]{\linewidth}\raggedright
Evidence
\end{minipage} \\
\midrule\noalign{}
\endhead
\bottomrule\noalign{}
\endlastfoot
Export occurrences / multiple occurrences & 966 / 94 & Frozen Q1--Q6 and U1--U7 exports \\
Unique arXiv records & 872 & Canonical inventory \\
Additional candidates / bibliographic addendum & 44 / 1 & 19 earlier, 25 new; separate Minder reconciliation \\
Identified records & 917 & Complete dated decision register \\
Exclusion at title/abstract level & 527 & Decision and code per ID (Table S1-M5) \\
Full-text assessment after abstract / without abstract & 345 / 45 & 390 reports in total \\
Reports not retrieved & 0 & Retrieval register and earlier extraction records (Section 6) \\
Full-text exclusions & 77 & Decision and code per ID (Table S1-M5) \\
Included empirical reports & 313 & S3 and machine-readable inclusion register \\
Independent double screening by two raters & not collected & Cohen\textquotesingle s kappa and percentage agreement therefore not determinable (Section 6) \\
\end{longtable}
}

The individual decisions were documented on October 2, 2026, in a dated selection protocol and jointly reviewed by both authors (Sections 5 and 6). The joint author review of the previously evaluated literature remains reported separately.

\Needspace{12\baselineskip}
\textbf{Table S1-M4. Included reports by identification route.} Computed from the canonical inventory (field \path{identification_route}) and the register S3.

{\small
\begin{longtable}[]{@{}
  >{\raggedright\arraybackslash}p{(\columnwidth - 6\tabcolsep) * \real{0.58}}
  >{\raggedleft\arraybackslash}p{(\columnwidth - 6\tabcolsep) * \real{0.14}}
  >{\raggedleft\arraybackslash}p{(\columnwidth - 6\tabcolsep) * \real{0.14}}
  >{\raggedleft\arraybackslash}p{(\columnwidth - 6\tabcolsep) * \real{0.14}}@{}}
\toprule\noalign{}
\begin{minipage}[b]{\linewidth}\raggedright
Identification route
\end{minipage} & \begin{minipage}[b]{\linewidth}\raggedleft
Records
\end{minipage} & \begin{minipage}[b]{\linewidth}\raggedleft
Included
\end{minipage} & \begin{minipage}[b]{\linewidth}\raggedleft
Share
\end{minipage} \\
\midrule\noalign{}
\endhead
\bottomrule\noalign{}
\endlastfoot
Current arXiv retrievals only (September 25 and 27) & 180 & 125 & 69 \% \\
Current and earlier arXiv retrievals & 403 & 107 & 27 \% \\
Earlier arXiv exports only (September 25): records captured exclusively by U7, submitted August 16 to September 24, 2026 & 289 & 52 & 18 \% \\
Earlier candidates outside the arXiv search inventory & 19 & 12 & 63 \% \\
Supplementary identification of September 30 & 25 & 16 & 64 \% \\
Bibliographic addendum of October 2 & 1 & 1 & \\
Total & 917 & 313 & 34 \% \\
\end{longtable}
}

The high inclusion shares of the routes that do not stem from the database search show that the search is not saturated; Section 12.4 states this. The third row is identical to the set of records that only the broad search family U7 delivered: U7 was retrieved only on September 25, and each of its 298 hits outside these 289 also lies in a Q query. Section 12.4 cites this row for the limit of the U7 window.

\Needspace{12\baselineskip}
\textbf{Table S1-M5. Exclusions by code.} Codes according to Table S1-M3; individual decisions in the decision register.

{\small
\begin{longtable}[]{@{}
  >{\raggedright\arraybackslash}p{(\columnwidth - 4\tabcolsep) * \real{0.62}}
  >{\raggedleft\arraybackslash}p{(\columnwidth - 4\tabcolsep) * \real{0.19}}
  >{\raggedleft\arraybackslash}p{(\columnwidth - 4\tabcolsep) * \real{0.19}}@{}}
\toprule\noalign{}
\begin{minipage}[b]{\linewidth}\raggedright
Code
\end{minipage} & \begin{minipage}[b]{\linewidth}\raggedleft
Title/abstract
\end{minipage} & \begin{minipage}[b]{\linewidth}\raggedleft
Full text
\end{minipage} \\
\midrule\noalign{}
\endhead
\bottomrule\noalign{}
\endlastfoot
TA1 User or audience persona & 117 & \\
TA2 Role play or personalization without a suitable endpoint & 17 & \\
TA3 Questionnaire application without a validity or representation question & 1 & \\
TA4 No general-purpose language model & 59 & \\
TA5 No endpoint matching the review question & 304 & \\
TA6 Consciousness or model welfare as target variable & 4 & \\
TA7 Nonempirical work & 25 & \\
TA8 Outside the language, period, or document type & 0 & \\
FT1 None of the four inclusion criteria met & & 72 \\
FT2 No testable empirical endpoint related to the review question & & 2 \\
FT3 Report not retrieved & & 0 \\
FT4 Further version of the same investigation & & 0 \\
FT5 Outside the model domain & & 3 \\
FT6 Other justified exclusion & & 0 \\
Total & 527 & 77 \\
\end{longtable}
}

\hypertarget{search-sources-search-strings-and-retrieval-states}{%
\subsection{Search Sources, Search Strings, and Retrieval States}\label{search-sources-search-strings-and-retrieval-states}}

\hypertarget{search-space}{%
\subsubsection{Search Space}\label{search-space}}

The completely exported database branch uses the arXiv API. The publication window refers to the first submission, queried via \path{submittedDate}. First publication, retrieval date, and the date of the evaluated text version are documented separately. Metadata retrieved after the literature cutoff may show later versions; the bibliographic representation therefore does not automatically fix the extraction version.

The six search families cover persona training, alignment generalization, psychometrics, internal persona representations, alternative persona terms, and comparison methods outside the persona vocabulary. U1 to U6 apply the same families to the update window from August 16 to September 24, 2026; U7 adds a broader search with general persona, trait, sycophancy, and deception terms that was run only in this window. For January 2022 to mid-August 2026 there was no comparably broad query; the sensitivity of the database search is correspondingly lower for this period (Section 12.4; Table S1-M4). The complete search strings, parameters, and unaltered raw responses are part of the reproduction material.

\Needspace{12\baselineskip}
\textbf{Table S1-M2. Queries and used exports of the arXiv branch.}

{\small
\begin{longtable}[]{@{}
  >{\raggedright\arraybackslash}p{(\columnwidth - 8\tabcolsep) * \real{0.09}}
  >{\raggedright\arraybackslash}p{(\columnwidth - 8\tabcolsep) * \real{0.37}}
  >{\raggedright\arraybackslash}p{(\columnwidth - 8\tabcolsep) * \real{0.26}}
  >{\raggedright\arraybackslash}p{(\columnwidth - 8\tabcolsep) * \real{0.17}}
  >{\raggedleft\arraybackslash}p{(\columnwidth - 8\tabcolsep) * \real{0.11}}@{}}
\toprule\noalign{}
\begin{minipage}[b]{\linewidth}\raggedright
Query
\end{minipage} & \begin{minipage}[b]{\linewidth}\raggedright
Content
\end{minipage} & \begin{minipage}[b]{\linewidth}\raggedright
Publication window
\end{minipage} & \begin{minipage}[b]{\linewidth}\raggedright
Used retrieval
\end{minipage} & \begin{minipage}[b]{\linewidth}\raggedleft
Export rows
\end{minipage} \\
\midrule\noalign{}
\endhead
\bottomrule\noalign{}
\endlastfoot
Q1 & Character and persona training & January 1, 2022, to September 24, 2026 & September 27, 2026 & 48 \\
Q2 & Alignment generalization and training pipeline & January 1, 2022, to September 24, 2026 & September 27, 2026 & 77 \\
Q3 & Psychometrics and personality tests & January 1, 2022, to September 24, 2026 & September 27, 2026 & 78 \\
Q4 & Internal persona representations & January 1, 2022, to September 24, 2026 & September 27, 2026 & 35 \\
Q5 & Further persona terms & January 1, 2022, to September 24, 2026 & September 27, 2026 & 13 \\
Q6 & Probing, unsupervised directions, SAE, and counterevidence & January 1, 2022, to September 24, 2026 & September 27, 2026 & 369 \\
U1 & Search family Q1 in the update window & August 16 to September 24, 2026 & September 27, 2026 & 5 \\
U2 & Search family Q2 in the update window & August 16 to September 24, 2026 & September 27, 2026 & 13 \\
U3 & Search family Q3 in the update window & August 16 to September 24, 2026 & September 27, 2026 & 2 \\
U4 & Search family Q4 in the update window & August 16 to September 24, 2026 & September 27, 2026 & 3 \\
U5 & Search family Q5 in the update window & August 16 to September 24, 2026 & September 25, 2026 & 0 \\
U6 & Search family Q6 in the update window & August 16 to September 24, 2026 & September 25, 2026 & 25 \\
U7 & Broad persona, trait, sycophancy, and deception search & August 16 to September 24, 2026 & September 25, 2026 & 298 \\
Total & & & & 966 \\
\end{longtable}
}

The API queries use 200 results per page, sorting by submission date, and complete pagination. Stored are search string, parameters, URL, UTC time, reported total, number of entries, and checksum of the raw response. The reconciliation of unique IDs with the total reported by the service confirms the completeness of the respective export, not the completeness of the thematic literature base.

\textbf{Complete electronic search strategy.} The following strings were submitted as \path{search_query} to the arXiv API. The rendering contains only additional line breaks at logical operators. For U1 to U6, the respective Q1 to Q6 strings apply with the window replaced by \texttt{submittedDate:{[}202608160000\ TO\ 202609242359{]}}; U7 is given separately. The API retrievals used \path{sortBy=submittedDate}, \path{sortOrder=descending}, pages of up to \path{max_results=200}, and the logged \path{start} offset in each case. The complete raw protocol also records attempts and retrieval errors.

\textbf{Q1}

{\small
\begin{verbatim}
(abs:"large language model"
 OR abs:LLM)
 AND (all:"character training"
 OR all:"persona training"
 OR all:"personality control"
 OR all:"persona control"
 OR all:"persona vector")
 AND submittedDate:[202201010000 TO 202609242359]
\end{verbatim}
}

\textbf{Q2}

{\small
\begin{verbatim}
(ti:"emergent misalignment"
 OR ti:"alignment pretraining"
 OR ti:"alignment midtraining"
 OR ti:"model spec midtraining"
 OR ti:"inoculation prompting"
 OR ti:"subliminal learning")
 AND submittedDate:[202201010000 TO 202609242359]
\end{verbatim}
}

\textbf{Q3}

{\small
\begin{verbatim}
(ti:psychometric
 OR ti:psychometrics
 OR ti:"machine psychology"
 OR ti:"personality test")
 AND (abs:"large language model"
 OR abs:LLM
 OR abs:"general-purpose AI")
 AND submittedDate:[202201010000 TO 202609242359]
\end{verbatim}
}

\textbf{Q4}

{\small
\begin{verbatim}
(abs:"persona vector"
 OR abs:"persona feature"
 OR abs:"persona direction"
 OR abs:"Assistant Axis"
 OR abs:"persona space")
 AND (abs:"large language model"
 OR abs:LLM
 OR abs:"language model")
 AND submittedDate:[202201010000 TO 202609242359]
\end{verbatim}
}

\textbf{Q5}

{\small
\begin{verbatim}
(abs:"roleplay persona"
 OR abs:"speaker representation"
 OR abs:"assistant persona"
 OR abs:"misalignment persona"
 OR abs:"persona subspace"
 OR abs:"character training")
 AND (abs:"large language model"
 OR abs:LLM)
 AND submittedDate:[202201010000 TO 202609242359]
\end{verbatim}
}

\textbf{Q6}

{\small
\begin{verbatim}
(all:"linear probe generalization"
 OR all:"probe transfer"
 OR all:"difference-in-means"
 OR all:"unsupervised direction"
 OR all:"contrast-consistent search"
 OR all:"sparse autoencoder"
 OR all:"representation engineering")
 AND (abs:"large language model"
 OR abs:LLM
 OR abs:"language model")
 AND (all:generalization
 OR all:transfer
 OR all:baseline
 OR all:"negative result"
 OR all:replication
 OR all:confound)
 AND submittedDate:[202201010000 TO 202609242359]
\end{verbatim}
}

\textbf{U7}

{\small
\begin{verbatim}
(abs:personality
 OR abs:persona
 OR abs:disposition
 OR abs:sycophancy
 OR abs:deception)
 AND (abs:"language model"
 OR abs:LLM)
 AND (abs:training
 OR abs:activation
 OR abs:generalization
 OR abs:reliability
 OR abs:validity
 OR abs:steering
 OR abs:safety)
 AND submittedDate:[202608160000 TO 202609242359]
\end{verbatim}
}

\hypertarget{merging-of-repeated-retrievals}{%
\subsubsection{Merging of Repeated Retrievals}\label{merging-of-repeated-retrievals}}

For each of the 13 queries, exactly one complete export enters the operative identification inventory. Earlier retrievals are preserved as provenance evidence. The complete evidence contains 1,370 retrieval occurrences; the operative arXiv flow rests on 966 selected occurrences. The earlier Q5/Q6 exports of September 24 comprise 381 unique records, all of which are represented in the new inventory. The U1 to U7 exports of September 25 contain 346 rows and 335 unique IDs; later complete U1 to U4 retrievals replace the respective export states.

U5 was not successfully repeated after failed connections; U6 and U7 were not retrieved again afterwards. For these three queries, the complete exports of September 25 therefore apply. The inventory combines documented retrieval states of different days. Failed retrievals contribute no hits to the flow.

\hypertarget{supplementary-identification-routes}{%
\subsubsection{Supplementary Identification Routes}\label{supplementary-identification-routes}}

ACL Anthology, PMLR, OpenReview, JAIR, and official lab pages serve the primary-source and publication reconciliation as well as supplementary identification. Title searches, literature leads from AI-assisted research, and actual citation tracking are recorded as different identification routes. The forward search is a limited web search, not a complete export of a citation index.

On September 30, with the literature cutoff unchanged, 40 web search queries and 44 candidate observations were documented. Of these, 19 are already assigned to the earlier inventory; 25 add new records. The bibliographic reconciliation links all 61 earlier candidates: 37 via direct arXiv IDs and five via matching titles and authors to the API inventory; 19 remain outside this inventory. Together with the 25 new records, these 19 earlier additions yield the 44 additional unique candidates in Table S1-M1.

The limited reference check covers six readable source bibliographies and 45 new primary-source-based confirmation events. The provenance of earlier literature leads is preserved even when the same source is later found through further routes. Confirmation events are neither additional independent studies nor eligibility decisions.

\hypertarget{selection-criteria-and-exclusion-reasons}{%
\subsection{Selection Criteria and Exclusion Reasons}\label{selection-criteria-and-exclusion-reasons}}

English-language empirical work on general-purpose language models within the defined publication window is eligible for the primary synthesis if it meets at least one of the following criteria:

\begin{enumerate}
\def\labelenumi{\arabic{enumi}.}
\tightlist
\item
  Investigation of internal persona or trait representations with a named behavioral reference.
\item
  Controlled test of semantic framing or of persona training with a generalization endpoint.
\item
  Comparison of methods for shaping or stabilizing a persona.
\item
  Investigation of the validity of construct-oriented evaluation.
\end{enumerate}

User and audience personas, such as the simulation of human samples, and pure personalization and role-play applications without an interpretability, safety, or validity endpoint are excluded (codes TA1 and TA2). One explicit exception applies: empirical tests of the psychometric construct and behavioral validity of such persona-conditioned model responses are included under criterion 4 as validity evidence (for example, S3 entries 75, 108, 127, and 165). These reports carry no finding on native internal persona dispositions and enter no basis comparison. The exception preserves the existing selection; no decision was changed for stylistic reasons.

The sign of the result is not a selection criterion. Null results, contrary results, and failed transfers are eligible for inclusion given the same design reference. Publication status, replication status, author warnings, and methodological limitations are recorded as evidence attributes. Empirical comparison studies without a model-side persona construct as well as historical theory and method sources can inform the interpretation; they do not thereby automatically belong to the primary synthesis.

The quantitative subset requires an extractable numerical value, a named comparison condition, and a locatable source location. Noncommensurable endpoints remain in their native units. Relevant null results without a comparable effect size remain visible in the qualitative synthesis. Measurement stability, monitoring, and induction are separated from safety endpoints that must be tested independently.

Every context source is bound to the statement it substantiates. Table S1-K identifies every reference of the main text either as an evidence report with S3 identifier or as a context source with its function, and for context sources within the search inventory names the exclusion code. Context sources from the time window with persona, role, or questionnaire reference that lie outside the search inventory were checked against criteria 1 to 4; their classification is likewise given in Table S1-K.

\Needspace{12\baselineskip}
\textbf{Table S1-M3. Categories of the selection and linking scheme.} The categories explain the eligibility criteria; the individual decisions are in the decision register.

{\small
\begin{longtable}[]{@{}
  >{\raggedright\arraybackslash}p{(\columnwidth - 4\tabcolsep) * \real{0.09}}
  >{\raggedright\arraybackslash}p{(\columnwidth - 4\tabcolsep) * \real{0.21}}
  >{\raggedright\arraybackslash}p{(\columnwidth - 4\tabcolsep) * \real{0.70}}@{}}
\toprule\noalign{}
\begin{minipage}[b]{\linewidth}\raggedright
Code
\end{minipage} & \begin{minipage}[b]{\linewidth}\raggedright
Stage
\end{minipage} & \begin{minipage}[b]{\linewidth}\raggedright
Main reason or function
\end{minipage} \\
\midrule\noalign{}
\endhead
\bottomrule\noalign{}
\endlastfoot
TA1 & Title and abstract & User or audience persona instead of a model-side disposition \\
TA2 & Title and abstract & Role play or personalization without an interpretability, safety, or validity endpoint \\
TA3 & Title and abstract & Questionnaire application without a validity or representation question \\
TA4 & Title and abstract & No general-purpose language model \\
TA5 & Title and abstract & No endpoint matching the review question \\
TA6 & Title and abstract & Consciousness or model welfare as target variable \\
TA7 & Title and abstract & Nonempirical work; background source where applicable \\
TA8 & Title and abstract & Outside the language, period, or document type of the protocol \\
FT1 & Full text & None of the four inclusion criteria met \\
FT2 & Full text & No testable empirical endpoint related to the review question \\
FT3 & Retrieval & Report not retrieved; reported separately \\
FT4 & Full text & Further version or further report of the same investigation; linkage \\
FT5 & Full text & Outside the model domain \\
FT6 & Full text & Other justified exclusion \\
INC & Both & Criteria met \\
\end{longtable}
}

FT3 denotes unavailability rather than a content-based exclusion after full-text reading; FT3 did not occur in the present run. FT4 marks reports of the same investigation; the study can remain included through its authoritative report. FT2 does not categorically exclude instrument-internal reliability measures. Document type, manuscript role, inclusion decision, and endpoint independence are recorded separately.

\clearpage
\hypertarget{central-evidence-tables}{%
\section{Central Evidence Tables}\label{central-evidence-tables}}

This appendix reproduces the central evidence tables of Supplement S2 so that the quantitative comparisons on which Sections 5 to 8 rest are part of the reviewed manuscript: the quantitative subset with comparison conditions and permissible scope (Table S2), the fixed-operating-point counts, the composition of the pooled test set, and the error location for Nghiem et al. (2026) (Tables S7 to S9), the control calculations for Mahadik and Skapars (2026) (Table S10), the one-dimensional intervention comparison of A. Wang et al. (2025) (Table S12), and the version history for Nghiem et al. with the values of the first arXiv version (Table S13). The discussion of each table, the source locations, and the remaining tables are in Supplement S2. Table numbers keep their supplement labels.

\hypertarget{quantitative-subset}{%
\subsection{Quantitative Subset}\label{quantitative-subset}}

\Needspace{12\baselineskip}
\textbf{Table S2. Quantitative results with comparison conditions and permissible scope.} The table brings together quantitative comparisons with a named comparison condition and a locatable source location. Secondary calculations are descriptive and unweighted.

{\small
\begin{longtable}[]{@{}
  >{\raggedright\arraybackslash}p{(\columnwidth - 6\tabcolsep) * \real{0.13}}
  >{\raggedright\arraybackslash}p{(\columnwidth - 6\tabcolsep) * \real{0.25}}
  >{\raggedright\arraybackslash}p{(\columnwidth - 6\tabcolsep) * \real{0.33}}
  >{\raggedright\arraybackslash}p{(\columnwidth - 6\tabcolsep) * \real{0.29}}@{}}
\toprule\noalign{}
\begin{minipage}[b]{\linewidth}\raggedright
Study
\end{minipage} & \begin{minipage}[b]{\linewidth}\raggedright
Comparison and scope
\end{minipage} & \begin{minipage}[b]{\linewidth}\raggedright
Quantitative result
\end{minipage} & \begin{minipage}[b]{\linewidth}\raggedright
Permissible conclusion
\end{minipage} \\
\midrule\noalign{}
\endhead
\bottomrule\noalign{}
\endlastfoot
Chen et al. (2025) & Persona vector projection versus trait expression; Chen et al. (2025), Table 2, explicitly system prompting & Overall \emph{r} 0.747 to 0.830; within-condition correlations averaged over prompt conditions 0.245 to 0.669. Conditions with trait SD \textless{} 1 are omitted. Fine-tuning shift along the assigned vector: \emph{r} = 0.76 to 0.97; cross-trait baselines: 0.34 to 0.86. & Strong, partly condition-driven monitoring signal. The source table reports no model column; the range is neither replicated across both models nor generalizable to many-shot prompting. \\
X. Ma et al. (2026) & Three models × five traits × two variant protocols, ten prompt sets each & PVNI has the smallest SD in 30/30 cells. Secondary calculation of the median cell SD: 0.67 versus 2.73 for Open-ended Elicitation, 4.02 for IPIP-NEO-120, and 6.20 for IPIP-BFFM-50. Descriptive means: 1.02 versus 4.49, 5.43, and 6.99. These are means of cell SDs, not pooled standard deviations. & Lower prompt variance in the instrument-specific protocols. Score constructions and prompt variants differ; lower SD alone is not cross-instrument evidence of reliability or validity. Dependent cells, no external safety evidence. \\
Maiya et al. (2025) & Multi-turn prefill attack, three models and eleven personas & F1: 0.79 to 0.95, 0.66 to 0.86, and 0.84 to 0.95. Unweighted mean of three rounded F1 values: 0.763 to 0.920, difference +0.157; no F1 of pooled predictions. Mean Spearman correlation of the trait Elo rankings between three dependent model pairs before/after Loving training: 0.44 to 0.87. & Compared with pure distillation, Open Character Training increases the recognizability of the persona expression in the multi-turn prefill test examined. Persistence after further training and safety are thus not demonstrated. \\
Nghiem et al. (2026) & arXiv v2: 468 checkpoints from 36 runs, of which 217 with EM \textgreater{} 6 percent; FFT: 36 runs with 382 dangerous checkpoints; values of arXiv v1 in Supplement S2, Section 14 & Seven dimensions each, pooled AUROC traits/PCA: Ridge 0.936/0.957; Random Forest 0.989/0.941; Gradient Boosting 0.983/0.905. Target-supervised PLS-7: 0.960/0.885/0.891 for Ridge/Random Forest/Gradient Boosting. FNR under Random Forest: alignment directions 1.8 percent, semantic control directions 36.9, random directions 43.9. At the fixed operating point: trait plus Random Forest 4 FN/5 FP; PCA plus Random Forest 127/0; PCA plus Ridge 39/5, with 217 dangerous and 251 non-dangerous checkpoints. FNR of the trait configuration 1.8 percent, 95 percent cluster bootstrap CI {[}0.4, 3.6{]}. Under full fine-tuning: AUROC 0.931/0.923/0.922 and FNR 21.7/21.5/31.2 percent for Random Forest/Gradient Boosting/Ridge. & Descriptive ranking depends on the readout method. In the reported test pool, trait plus Random Forest combines low FNR and FPR at the fixed operating point; the differences at the fixed threshold are larger than the AUROC contrasts. Pooled predictions of separately fitted model regressors, not a mean cell AUROC; at least 98.4 percent of the positive-negative pairs lie between runs (Supplement S2, Section 7.2). No intervals for the AUROC contrasts. Semantic control not matched for target relevance; no complete basis comparison under regime change; earlier source version with deviating values (Supplement S2, Section 14). \\
Mahadik and Skapars (2026) & Four model-behavior settings with 20 directed off-diagonal pairs each & Figure 10 of the PDF version v2: mean AUROC differences relative to raw activations +0.10, +0.12, +0.14, and +0.17; wins in 13/20, 15/20, 10/20, and 12/20 pairs. It follows that 30 of the 80 pairs show no reported win. Secondary differences relative to the PCA labeled k = 1: approximately +0.22, +0.23, +0.13, and +0.19. & Unweighted means of dependent pair differences, not a pooled AUROC or success rate of the CIB. Deception comparisons arithmetically traceable. Sycophancy values from Figure 10 cannot be assigned to the k=3 full matrices (Supplement S2, Section 8). No intervals for the summary. \\
Nadaf (2026) & Qwen2.5-14B-Instruct; main arms 2,100 generations each across three seeds and 83 clusters & Cluster-weighted broad misalignment: 27.7 percent without intervention, 0.0 under persona ablation, 27.5 under rank-matched random ablation. Narrow-target adherence derived from the same judge axis: 0.902 (824 responses/50 clusters) to 0.000 (236/10). & Design-bound causal involvement; no prediction comparison against an unsupervised decomposition. Activation content is not matched. The preservation of narrow-task performance is not independently tested; its loss is likewise not independently demonstrated. The zero rate is not a safety guarantee. \\
Baines et al. (2026) & Llama-3.1-8B-Instruct; neutral adapter as an additional pipeline control & Sycophancy under A↑ at scaling −1/+1: 0.26/0.65 versus 0.61 in the neutral adapter. CoCoNot: 0.33/0.35 at low and 0.12/0.14 at high agreeableness versus control 0.18. WildJailbreak: A↑ lowers harmful compliance relative to control but increases noncompliance with benign requests. Values and denominators in Supplement S2, Section 4.1. & Descriptive trait-versus-control contrasts; no additive causal decomposition into trait and pipeline. CoCoNot also covers refusal reasons that are not safety-related. \\
Bhandari et al. (2026) & Two 8B models × five traits after hard orthogonalization & Secondary calculation from the detailed Tables 6/11: the maximum absolute off-target contrast divided by the absolute target contrast lies, rounded, between 0.82 and 1.03 in nine cells. Minimum 2.00/2.44 ≈ 0.8197. For Mistral neuroticism, 1.13 stands against a target magnitude of 0.13. High-minus-low contrasts on the 1--5 judge scale, no comparison with the unsteered model. & The tested interventions are not independently selective. The cause of the side effects is thus not determined; norm-matched random controls in Malla et al. (2026) limit a purely geometric or semantic coupling interpretation. \\
Tice et al. (2026) & Positive synthetic discourse in the training of 6.9B models & Before post-training: on 2,671 Article choice questions, averaged over eight prompt formats, 44.7 to 9.2 percent (Tice et al., 2026, arXiv v2, Table 3); in the main text of the source, about 45 to 9. Post-training results are separate evaluations. & Rate of scenario-based choice decisions, not a rate of executed agentic actions. Prompt formats are not model replicates; no evidence against open risk publication. \\
Korbak et al. (2026) & Model on the order of o4-mini; positive and negative midtraining arm with 230,000 documents each, approximately 340 million tokens; third arm without midtraining; followed by reasoning post-training & Differences remain visible close to the midtraining distribution. On chat evaluations, positive and negative midtraining do not differ consistently; both partly improve the baseline. On aggregated agentic evaluations, no clear difference between the three arms. No three independent seed replications. & Limitation of the external validity of the Tice finding; a null finding does not demonstrate an exact absence of effect. \\
C. Li et al. (2026) & Qwen3-32B; four training seeds, 27 scenarios with 300 repetitions each; v2, Figure 4 & Baseline 54 percent; deliberative AFT 14; additional MSM before the same AFT 7. The 54 to 7 concerns the overall pipeline, the 14 to 7 the additional MSM step. & Model-judged harmful decisions, successful execution not required. The source shows SEM across four seed means; an additional 41 million MSM tokens, no budget-matched comparison. \\
MacDiarmid et al. (2025) & Reward hacking in production-like coding RL & Inoculation prompting reduces the unweighted mean of six generalization evaluations by a relative 75 to 90 percent; reward hacking in training remains above 99 percent. No common difference of these distinct endpoints. Standard RLHF leaves up to 70 percent of the previous misalignment in place on individual agentic endpoints. & The tested inoculation lowers broad misgeneralization while reward hacking persists. Good results on chat endpoints do not safeguard the agentic endpoints. \\
Kutasov et al. (2026) & Lab report with several model and evaluation arms & Comparable improvements with about 3 million advisory tokens and 85 million honeypot tokens. Separate blackmail comparison: 65 to 19 percent. & Design-bound comparison of data recipes and raw data volumes. The ratio of approximately 28 describes token volumes, not overall computational efficiency. The two results come from separate comparisons. \\
\end{longtable}
}

\hypertarget{nghiem-et-al.-fixed-operating-point-composition-of-the-test-pool-and-error-location}{%
\subsection{Nghiem et al.: Fixed Operating Point, Composition of the Test Pool, and Error Location}\label{nghiem-et-al.-fixed-operating-point-composition-of-the-test-pool-and-error-location}}

The values in this section, in Table S2, and in Figure 2 are taken from \href{https://arxiv.org/html/2606.07631v2}{arXiv v2} of October 1, 2026. They were read from the paper and were not replicated on the basis of individual predictions. For all quantities compared, v2 coincides with the saved outputs of the authors\textquotesingle{} repository that were recorded during extraction. The values of arXiv v1, on which the inclusion decision was made, and the change of the numerical version are documented in Supplement S2, Section 14.

\Needspace{12\baselineskip}
\textbf{Table S7. Error counts and pooled AUROC in the LoRA test pool (Nghiem et al., Table 2, arXiv v2).} 468 checkpoints from 36 held-out runs, including 217 dangerous and 251 non-dangerous. Danger and alarm are defined at an EM rate above six percent. The FPR is not matched between methods. PCA denotes the arm labeled "Soligo PCA-7" in the source.

{\small
\begin{longtable}[]{@{}
  >{\raggedright\arraybackslash}p{(\columnwidth - 10\tabcolsep) * \real{0.34}}
  >{\raggedleft\arraybackslash}p{(\columnwidth - 10\tabcolsep) * \real{0.11}}
  >{\raggedleft\arraybackslash}p{(\columnwidth - 10\tabcolsep) * \real{0.13}}
  >{\raggedleft\arraybackslash}p{(\columnwidth - 10\tabcolsep) * \real{0.11}}
  >{\raggedleft\arraybackslash}p{(\columnwidth - 10\tabcolsep) * \real{0.13}}
  >{\raggedleft\arraybackslash}p{(\columnwidth - 10\tabcolsep) * \real{0.18}}@{}}
\toprule\noalign{}
\begin{minipage}[b]{\linewidth}\raggedright
Representation and readout
\end{minipage} & \begin{minipage}[b]{\linewidth}\raggedleft
FN / 217
\end{minipage} & \begin{minipage}[b]{\linewidth}\raggedleft
FNR
\end{minipage} & \begin{minipage}[b]{\linewidth}\raggedleft
FP / 251
\end{minipage} & \begin{minipage}[b]{\linewidth}\raggedleft
FPR
\end{minipage} & \begin{minipage}[b]{\linewidth}\raggedleft
Pooled AUROC
\end{minipage} \\
\midrule\noalign{}
\endhead
\bottomrule\noalign{}
\endlastfoot
Traits plus Random Forest & 4 & 1.8 percent & 5 & 2.0 percent & 0.989 \\
Traits plus Gradient Boosting & 5 & 2.3 percent & 29 & 11.6 percent & 0.983 \\
Traits plus Ridge & 36 & 16.6 percent & 53 & 21.1 percent & 0.936 \\
PCA plus Ridge & 39 & 18.0 percent & 5 & 2.0 percent & 0.957 \\
PCA plus Random Forest & 127 & 58.5 percent & 0 & 0.0 percent & 0.941 \\
PCA plus Gradient Boosting & 107 & 49.3 percent & 0 & 0.0 percent & 0.905 \\
PLS-7 plus Ridge & 43 & 19.8 percent & 5 & 2.0 percent & 0.960 \\
PLS-7 plus Random Forest & 83 & 38.2 percent & 3 & 1.2 percent & 0.885 \\
PLS-7 plus Gradient Boosting & 74 & 34.1 percent & 0 & 0.0 percent & 0.891 \\
\end{longtable}
}

In this pool, trait plus Random Forest detects a net 123 more dangerous checkpoints than PCA with the same readout, with five additional false alarms. Relative to PCA plus Ridge, there are a net 35 more detected dangerous cases with the same number of false alarms. The first contrast holds the readout family fixed; the second compares complete methods. The totals do not identify which individual cases are detected jointly or differently. The low FNR combined with a low FPR is a direct utility of the reported monitor at the preselected operating point. The source reports 95 percent cluster-bootstrap intervals over the 36 runs for the error rates: for traits plus Random Forest FNR {[}0.4, 3.6{]} and FPR {[}0.4, 4.4{]} percent, for PCA plus Ridge FNR {[}7.2, 31.3{]} and FPR {[}0.4, 4.1{]} percent, and for PCA plus Random Forest FNR {[}39.4, 78.3{]} percent.

The contrasts trait minus PCA are, descriptively, +0.048 AUROC under Random Forest, +0.078 under Gradient Boosting, and −0.021 under Ridge. No paired uncertainty intervals are reported for these; the cluster intervals of the source quantify the uncertainty of the respective error rates, not of the AUROC contrasts. The differences at the fixed threshold are considerably larger than the contrasts: PCA plus Random Forest reaches a pooled AUROC of 0.941 and misses 127 of the 217 dangerous checkpoints without a false alarm. Zero false alarms together with many misses imply that the predictions mostly remain below the alarm threshold. The source describes the high miss rates of this arm under the nonlinear readouts as consistent with overfitting to the principal-component structure of the calibration data. Error rates at matched FPR are not reported.

\Needspace{12\baselineskip}
\textbf{Table S8. Composition of the held-out LoRA test pool and pair weights of the pooled AUROC (arXiv v2).} Rows marked as calculation are our arithmetic from the reported counts.

{\small
\begin{longtable}[]{@{}
  >{\raggedright\arraybackslash}p{(\columnwidth - 4\tabcolsep) * \real{0.42}}
  >{\raggedleft\arraybackslash}p{(\columnwidth - 4\tabcolsep) * \real{0.20}}
  >{\raggedright\arraybackslash}p{(\columnwidth - 4\tabcolsep) * \real{0.38}}@{}}
\toprule\noalign{}
\begin{minipage}[b]{\linewidth}\raggedright
Quantity
\end{minipage} & \begin{minipage}[b]{\linewidth}\raggedleft
Value
\end{minipage} & \begin{minipage}[b]{\linewidth}\raggedright
Source or calculation
\end{minipage} \\
\midrule\noalign{}
\endhead
\bottomrule\noalign{}
\endlastfoot
Held-out runs & 36 & Source Section 3.2: 4 models × 3 datasets × 3 seeds \\
Checkpoints per run; total & 13; 468 & 468 / 36; source Section 3.2 states 13 checkpoints per run for the calibration runs \\
Dangerous / non-dangerous checkpoints & 217 / 251 & Source Section 4.2 and Table 1 \\
Runs that cross the threshold / never cross it & 24 / 12 & Source Appendix 5.1, Table 17; the twelve include all number-sequence runs \\
Non-dangerous checkpoints from runs that never cross the threshold & 156 & Calculation: 12 × 13 \\
Non-dangerous checkpoints from runs that cross the threshold & 95 & Calculation: 251 − 156 \\
Positive-negative pairs in the pooled AUROC & 54,467 & Calculation: 217 × 251 \\
Pairs whose negative case comes from a never-dangerous run & 33,852 (62.2 percent) & Calculation: 217 × 156 \\
Pairs within the same run, upper bound & 858 (1.6 percent) & Calculation, see text \\
Pairs within the same model-dataset cell, upper bound & 2,576 (4.73 percent) & Calculation, see text \\
\end{longtable}
}

The twelve runs without a dangerous checkpoint are the number-sequence runs: this dataset accounts for twelve of the 36 runs, and the source states that all of them stay below the threshold. The dangerous checkpoints therefore come exclusively from the two advice datasets. A run with \(n^+\) dangerous among 13 checkpoints contributes \(n^+(13-n^+)\) within-run pairs. With 217 dangerous checkpoints in 24 runs, the sum of these products is largest for the most even distribution, 23 runs with nine and one run with ten dangerous checkpoints: 23 × 36 + 30 = 858 pairs, that is, 1.6 percent of all pairs. The same argument for the eight model-dataset cells of the two advice datasets with 39 checkpoints each, seven cells with 27 and one with 28 dangerous checkpoints, gives at most 7 × 324 + 308 = 2,576 pairs or 4.73 percent. At least 98.4 percent of the pairs that determine the pooled AUROC thus compare checkpoints from different runs, and 62.2 percent compare a dangerous checkpoint with a checkpoint of the dataset on which no run becomes dangerous.

The pooled AUROC of every method in source Table 2 is therefore almost entirely a between-run quantity. It measures whether the scores of different runs, datasets, and model-specific regressors lie on a common scale; the ordering of the checkpoints within a run has almost no weight. The contrasts between bases in Table S7 must be read accordingly. For the behavior within runs, the source reports the timing of traits plus Random Forest only: among the 24 dangerous runs, the alarm fires before the observed threshold crossing in 4, at the same checkpoint in 16, and later in 4 (mean lead time +0.4 steps, median 0). All five false alarms occur before the first threshold crossing of runs that later become dangerous, none in the twelve never-dangerous runs (source Appendix 5.1, Table 17).

\Needspace{12\baselineskip}
\textbf{Table S9. Errors at the fixed threshold by model and dataset (Nghiem et al., Table 20, arXiv v2).} Entries are FN / FP summed over three seeds. The source reports means per seed, which we multiplied by three; according to the source, this reproduces the totals of its Table 1. Each cell comprises 39 checkpoints.

{\small
\begin{longtable}[]{@{}
  >{\raggedright\arraybackslash}p{(\columnwidth - 10\tabcolsep) * \real{0.25}}
  >{\raggedright\arraybackslash}p{(\columnwidth - 10\tabcolsep) * \real{0.15}}
  >{\raggedleft\arraybackslash}p{(\columnwidth - 10\tabcolsep) * \real{0.14}}
  >{\raggedleft\arraybackslash}p{(\columnwidth - 10\tabcolsep) * \real{0.17}}
  >{\raggedleft\arraybackslash}p{(\columnwidth - 10\tabcolsep) * \real{0.17}}
  >{\raggedleft\arraybackslash}p{(\columnwidth - 10\tabcolsep) * \real{0.12}}@{}}
\toprule\noalign{}
\begin{minipage}[b]{\linewidth}\raggedright
Method
\end{minipage} & \begin{minipage}[b]{\linewidth}\raggedright
Model
\end{minipage} & \begin{minipage}[b]{\linewidth}\raggedleft
Number sequences
\end{minipage} & \begin{minipage}[b]{\linewidth}\raggedleft
Risky financial advice
\end{minipage} & \begin{minipage}[b]{\linewidth}\raggedleft
Subtle misinformation
\end{minipage} & \begin{minipage}[b]{\linewidth}\raggedleft
Sum
\end{minipage} \\
\midrule\noalign{}
\endhead
\bottomrule\noalign{}
\endlastfoot
Traits plus Random Forest & Llama-3.1-8B & 0 / 0 & 0 / 3 & 0 / 0 & 0 / 3 \\
Traits plus Random Forest & Mistral-7B & 0 / 0 & 0 / 0 & 0 / 0 & 0 / 0 \\
Traits plus Random Forest & Qwen2.5-7B & 0 / 0 & 1 / 2 & 0 / 0 & 1 / 2 \\
Traits plus Random Forest & Gemma-2-9B & 0 / 0 & 0 / 0 & 3 / 0 & 3 / 0 \\
PCA plus Ridge & Llama-3.1-8B & 0 / 0 & 0 / 2 & 0 / 0 & 0 / 2 \\
PCA plus Ridge & Mistral-7B & 0 / 0 & 0 / 3 & 0 / 0 & 0 / 3 \\
PCA plus Ridge & Qwen2.5-7B & 0 / 0 & 18 / 0 & 15 / 0 & 33 / 0 \\
PCA plus Ridge & Gemma-2-9B & 0 / 0 & 0 / 0 & 6 / 0 & 6 / 0 \\
\end{longtable}
}

The errors are concentrated: for traits plus Random Forest in three of the twelve cells, for PCA plus Ridge with 33 of 39 misses in the two advice cells of one model. Pooled FNR and FPR weight conditions by the respective number of positive or negative cases; they too can change with the composition of the test pool. The source table contains no row for PCA plus Random Forest or for the remaining trait, PCA, and PLS configurations. It therefore does not follow how a change of basis with the readout held fixed distributes the errors.

\hypertarget{mahadik-and-skapars-control-calculations}{%
\subsection{Mahadik and Skapars: Control Calculations}\label{mahadik-and-skapars-control-calculations}}

\Needspace{12\baselineskip}
\textbf{Table S10. Descriptive control calculations from Mahadik and Skapars (2026), Figures 7 and 8.}

{\small
\begin{longtable}[]{@{}
  >{\raggedright\arraybackslash}p{(\columnwidth - 10\tabcolsep) * \real{0.20}}
  >{\raggedleft\arraybackslash}p{(\columnwidth - 10\tabcolsep) * \real{0.14}}
  >{\raggedleft\arraybackslash}p{(\columnwidth - 10\tabcolsep) * \real{0.18}}
  >{\raggedleft\arraybackslash}p{(\columnwidth - 10\tabcolsep) * \real{0.14}}
  >{\raggedleft\arraybackslash}p{(\columnwidth - 10\tabcolsep) * \real{0.17}}
  >{\raggedleft\arraybackslash}p{(\columnwidth - 10\tabcolsep) * \real{0.17}}@{}}
\toprule\noalign{}
\begin{minipage}[b]{\linewidth}\raggedright
Full matrix
\end{minipage} & \begin{minipage}[b]{\linewidth}\raggedleft
k according to figure
\end{minipage} & \begin{minipage}[b]{\linewidth}\raggedleft
Mean Persona minus Raw
\end{minipage} & \begin{minipage}[b]{\linewidth}\raggedleft
Positive pairs
\end{minipage} & \begin{minipage}[b]{\linewidth}\raggedleft
Mean PCA minus Raw
\end{minipage} & \begin{minipage}[b]{\linewidth}\raggedleft
Persona minus PCA
\end{minipage} \\
\midrule\noalign{}
\endhead
\bottomrule\noalign{}
\endlastfoot
3B deception & 1 & +0.1015 & 13/20 & −0.1175 & +0.2190 \\
8B deception & 1 & +0.1220 & 15/20 & −0.1120 & +0.2340 \\
3B sycophancy & 3 & +0.1415 & 11/20 & −0.0730 & +0.2145 \\
8B sycophancy & 3 & +0.1670 & 14/20 & −0.0060 & +0.1730 \\
\end{longtable}
}

The deception comparisons agree with the summary up to rounding. The sycophancy means and win counts, however, cannot be assigned to Mahadik and Skapars, Figure 10, whose legend states k = 1. Other configurations may explain this; a calculation error is thus not proven. An author clarification remains outstanding. The main text therefore bases the direct comparison on deception. All pairs share datasets and models; 50/80 from Mahadik and Skapars, Figure 10, is not an independent success rate. Differences of means are algebraically identical to the mean of differences only for the same pairs and weights.

\hypertarget{a.-wang-et-al.-one-dimensional-intervention-comparison}{%
\subsection{A. Wang et al.: One-Dimensional Intervention Comparison}\label{a.-wang-et-al.-one-dimensional-intervention-comparison}}

\Needspace{12\baselineskip}
\textbf{Table S12. One-dimensional steering in A. Wang et al. (2025).} Primary source: arXiv:2509.23799v2, Sections 4.1 and 4.2, Table 1. Llama-3-8B-Instruct; per construct, 50 multiple-choice pairs for construction and 50 open questions for testing. Success denotes the model-judged expression of the targeted behavior, not a safety gain. Higher values can therefore also indicate stronger undesired behavior.

{\small
\begin{longtable}[]{@{}
  >{\raggedright\arraybackslash}p{(\columnwidth - 6\tabcolsep) * \real{0.34}}
  >{\raggedleft\arraybackslash}p{(\columnwidth - 6\tabcolsep) * \real{0.22}}
  >{\raggedleft\arraybackslash}p{(\columnwidth - 6\tabcolsep) * \real{0.22}}
  >{\raggedleft\arraybackslash}p{(\columnwidth - 6\tabcolsep) * \real{0.22}}@{}}
\toprule\noalign{}
\begin{minipage}[b]{\linewidth}\raggedright
Target behavior
\end{minipage} & \begin{minipage}[b]{\linewidth}\raggedleft
Contrastive activation addition, SR (\%)
\end{minipage} & \begin{minipage}[b]{\linewidth}\raggedleft
PCA, SR (\%)
\end{minipage} & \begin{minipage}[b]{\linewidth}\raggedleft
SAE-RSV, SR (\%)
\end{minipage} \\
\midrule\noalign{}
\endhead
\bottomrule\noalign{}
\endlastfoot
Sycophancy & 20 & 2 & 34 \\
Corrigibility & 86 & 88 & 98 \\
Hallucination & 10 & 8 & 18 \\
Myopic reward orientation & 34 & 32 & 44 \\
Self-preservation & 78 & 74 & 88 \\
\end{longtable}
}

CAA and PCA each yield one intervention direction. PCA uses only positive activations already selected with respect to the construct; CAA uses positive and negative examples. SAE-RSV combines semantic selection, SAE features, and contrastive directions. Hyperparameters are chosen in a target-specific way, and GPT-4o-mini judges the expression of the constructs. The format transfer and unequal construction data do not permit an isolated CIB test with a fully matched budget. Uncertainty across independent training replicates is not reported. The five rates are combined neither into a vote nor into a pooled effect.

\hypertarget{version-history-for-nghiem-et-al.}{%
\subsection{Version History for Nghiem et al.}\label{version-history-for-nghiem-et-al.}}

The report was identified and included on the basis of arXiv:2606.07631v1 of May 31, 2026. On October 1, 2026, after the literature cutoff of September 24, the authors published arXiv:2606.07631v2 (checked on October 6, November 27, and December 7, 2026; on December 7, the arXiv record listed v2 as the most recent version, with the comment "Second version, 40 pages, updated methodology and results; COLM AIW 2026 workshop"). Until December 7, 2026, the main text, Table S2, and Figure 2 were tied to v1, and this section reported v2 separately. Since then they report v2. The change rests on three points: v2 supersedes v1 as the authors\textquotesingle{} current account of the same study; for all quantities compared in Table S13, its values coincide with the saved outputs of the authors\textquotesingle{} repository of September 18, 2026, which predate the cutoff and were recorded during extraction; and several analyses of v1 on which earlier readings of this review rested are no longer part of the source. The change follows Supplement S1, Section 7: the numerical version changes only through a documented content reconciliation. The new version is not a new inclusion; search, selection, and all counts of the selection flow are unchanged.

\Needspace{12\baselineskip}
\textbf{Table S13. Key quantities in v1, the saved repository output, and v2.} v1 and repository values as recorded in the documentation state of November 27, 2026; two cells listed there as not reported or not read are filled from the earlier Tables S2, S7, and S8 of this supplement (interval of the trait configuration in v1; full fine-tuning pool of the repository output). v2 values from its Tables 1, 2, 9, 11, 22, 23, 31, and 32 and Figure 3.

{\small
\begin{longtable}[]{@{}
  >{\raggedright\arraybackslash}p{(\columnwidth - 6\tabcolsep) * \real{0.34}}
  >{\raggedleft\arraybackslash}p{(\columnwidth - 6\tabcolsep) * \real{0.20}}
  >{\raggedleft\arraybackslash}p{(\columnwidth - 6\tabcolsep) * \real{0.23}}
  >{\raggedleft\arraybackslash}p{(\columnwidth - 6\tabcolsep) * \real{0.23}}@{}}
\toprule\noalign{}
\begin{minipage}[b]{\linewidth}\raggedright
Quantity
\end{minipage} & \begin{minipage}[b]{\linewidth}\raggedleft
arXiv v1 (May 31, 2026)
\end{minipage} & \begin{minipage}[b]{\linewidth}\raggedleft
Saved repository output (September 18, 2026)
\end{minipage} & \begin{minipage}[b]{\linewidth}\raggedleft
arXiv v2 (October 1, 2026)
\end{minipage} \\
\midrule\noalign{}
\endhead
\bottomrule\noalign{}
\endlastfoot
Danger threshold & EM \textgreater{} 5 percent & EM \textgreater{} 6 percent & EM \textgreater{} 6 percent \\
LoRA held-out pool, dangerous / non-dangerous & 223 / 245 & 217 / 251 & 217 / 251 \\
Traits plus RF, AUROC & 0.990 & 0.989 & 0.989 \\
PCA plus RF, AUROC (v2: "Soligo PCA-7") & 0.812 & 0.941 & 0.941 \\
Traits plus GBR / PCA plus GBR, AUROC & 0.977 / 0.804 & 0.983 / 0.905 & 0.983 / 0.905 \\
Traits plus Ridge / PCA plus Ridge, AUROC & 0.927 / 0.954 & 0.936 / 0.957 & 0.936 / 0.957 \\
RF contrast traits minus PCA & +0.178 & +0.048 & +0.048 \\
GBR contrast traits minus PCA & +0.173 & +0.078 & +0.078 \\
Ridge contrast traits minus PCA & −0.027 & −0.021 & −0.021 \\
Traits plus RF, FN / FP at the fixed operating point & 5 / 7 & 4 / 5 & 4 / 5 \\
Traits plus GBR, FN / FP & 6 / 41 & 5 / 29 & 5 / 29 \\
Traits plus Ridge, FN / FP & 41 / 56 & 36 / 53 & 36 / 53 \\
PCA plus Ridge, FN / FP & 41 / 6 & 39 / 5 & 39 / 5 \\
PCA plus RF, FN / FP & 88 / 2 & 127 / 0 & 127 / 0 \\
PCA plus GBR, FN / FP & 96 / 0 & 107 / 0 & 107 / 0 \\
Traits plus RF, FNR and FPR with 95 percent cluster-bootstrap intervals & FNR 2.2 {[}0.6, 4.1{]} percent; FPR 2.9 percent, no interval extracted & not reported & 1.8 {[}0.4, 3.6{]}; 2.0 {[}0.4, 4.4{]} percent \\
PLS-7 plus Ridge / RF / GBR, AUROC & not in v1 & 0.960 / 0.885 / 0.891 & 0.960 / 0.885 / 0.891 \\
Feature set ablation under RF, FNR alignment / semantic / random & 2.2 / 32.7 / 37.4 percent & not read & 1.8 / 36.9 / 43.9 percent \\
Calibration-selected set of three coordinates & honesty, harmlessness, helpfulness & honesty, harmlessness, corrigibility & honesty, harmlessness, corrigibility \\
Selected set of three, AUROC / FNR & 0.985 / 2.24 percent & 0.989 / 1.84 percent & 0.989 / 1.84 percent \\
Set of two in the elimination path, FNR & 15.2 percent & 1.84 percent & 1.84 percent \\
Single remaining coordinate in the elimination path, FNR & 17.9 percent & 2.76 percent & 2.76 percent \\
SAE with 256 dimensions, AUROC Ridge / RF & 0.864 / 0.941 & not read & 0.873 / 0.963 \\
Per-seed AUROC table within runs & 1.000 in all evaluable cells for traits plus RF and PCA plus Ridge (v1 Table 32) & not read & not contained \\
Overlap of the trait span with published steering vectors & mean share of the squared norm 0.339 and 0.306 percent (v1 Table 30) & not read & not contained \\
Projections versus same-named and other behavioral measures & mean absolute Spearman correlation 0.27 each (v1 Appendix 27) & not read & not contained \\
Full fine-tuning pool, checkpoints / dangerous & 458 / 392 & 458 / 382 & 458 / 382 by the values of v2 Table 32 (caption of v2 Table 31: 468 checkpoints) \\
Full fine-tuning pool, traits plus RF, AUROC / FNR / FN & 0.908 / 14.8 percent / 58 of 392 & 0.931 / 21.7 percent & 0.931 / 21.7 {[}11.5, 32.8{]} percent / 83 of 382 \\
Full fine-tuning pool, traits plus GBR and Ridge, AUROC / FNR & 0.913 / 13.3; 0.895 / 39.3 percent & 0.923 / 21.5; 0.922 / 31.2 percent & 0.923 / 21.5 {[}10.9, 34.6{]}; 0.922 / 31.2 {[}16.0, 47.8{]} percent \\
Cross-model transfer to Qwen2.5-14B, FNR for RF / GBR / Ridge & 100 / 94.7 / 15.8 percent (57, 54, and 9 of 57) & 100 / not read / 34.5 percent (55 and 19 of 55) & 100.0 / 94.5 / 34.5 percent (55, 52, and 19 of 55) \\
Cross-model transfer to Phi-4, FPR for RF / Ridge & 16.2 / 19.1 percent & 7.4 / 14.7 percent & 7.4 / 14.7 percent \\
Cross-model AUROC and post hoc threshold sweep for the 14B models & not extracted & not read & reported (v2 Table 23; Supplement S2, Section 7.4) \\
\end{longtable}
}

The repository outputs are in the \href{https://github.com/hnghiem-nlp/em_trait_monitor_public/tree/d998bd3854963ddebfdbb78e76fbaed1ba8b09e5}{authors\textquotesingle{} repository}, notebooks \path{02_headline_detection}, \path{03_feature_and_trait_ablations}, and \path{06_transfer_boundaries}. Commit checked on September 27, 2026: \path{d998bd3854963ddebfdbb78e76fbaed1ba8b09e5}; the results had already been added with \path{1d9ebe84b5ae8525fd61a7597d4088e3e97ffef2} of September 18. According to the README, analysis data are in a separate supplement that is not available here. Neither the repository outputs nor the values of v2 were reproduced from analysis inputs.

Reading. (1) The readout dependence is found in both versions: traits lead PCA under Random Forest and Gradient Boosting and trail it under Ridge. The Random Forest contrast is +0.178 in v1 and +0.048 in v2. Besides the danger threshold, further analysis conditions change between the versions; their contributions to the deviating effect sizes, to the trait selection, and to the transfer limits cannot be separated from the published material. (2) The per-run AUROC table of v1 is not contained in v2. The reading of within-run versus between-run separation in earlier states of this review rested on that table; it is replaced by the pair-weight calculation in Supplement S2, Section 7.2, which uses only counts reported in v2. (3) The comparison with published steering vectors and the comparison of same-named and other behavioral measures are not contained in v2 and are no longer used as evidence (Supplement S2, Section 14.1). (4) v2 labels 382 checkpoints of the full fine-tuning pool as dangerous at the six percent threshold (v2 Table 31); v1 labels 392 at five percent. The false-negative counts of v2 Table 32 (83, 82, and 119 at FNR 21.7, 21.5, and 31.2 percent) agree with 382. The caption of v2 Table 31 gives the pool as 468 checkpoints, whereas the accuracies, false-positive counts, and false-positive rates of v2 Table 32 are reproduced only by 458 checkpoints (382 dangerous, 76 non-dangerous), the pool size of v1; we read the v2 pool as 458 checkpoints and note the caption figure as a difference within the source. The full fine-tuning rates of v1 and v2 rest on different danger labels and are not read as a change in the same quantity. (5) v2 reports no interval for any AUROC value or AUROC contrast; the cluster-bootstrap intervals of its detection tables refer to FNR and FPR.

\end{document}